\RequirePackage[T1]{fontenc}
\documentclass[journal]{IEEEtran}
\usepackage{iftex}
\ifPDFTeX\else
  \usepackage[no-math]{fontspec}
  \IfFileExists{fonts/times.ttf}{
    \setmainfont{times.ttf}[Path=fonts/,BoldFont=timesbd.ttf,
      ItalicFont=timesi.ttf,BoldItalicFont=timesbi.ttf,Ligatures=TeX]
  }{
    \IfFontExistsTF{Times New Roman}{\setmainfont{Times New Roman}[Ligatures=TeX]}{
      \IfFontExistsTF{texgyretermes-regular.otf}{
        \setmainfont{texgyretermes-regular.otf}[
          BoldFont=texgyretermes-bold.otf,
          ItalicFont=texgyretermes-italic.otf,
          BoldItalicFont=texgyretermes-bolditalic.otf,
          Ligatures=TeX]
      }{\setmainfont{DejaVu Serif}[Ligatures=TeX]}
    }
  }
\fi
\usepackage{amsmath,amssymb}
\usepackage{graphicx,array,booktabs,multirow}
\usepackage{cite}
\usepackage{tikz}
\usetikzlibrary{arrows.meta,positioning,calc}
\definecolor{egBlue}{HTML}{175784}
\definecolor{egRust}{HTML}{9D4620}
\definecolor{egTeal}{HTML}{1E6F60}
\definecolor{egPlum}{HTML}{685084}
\definecolor{egGray}{HTML}{494949}
\definecolor{uniBlueFill}{HTML}{DAEAF6}
\definecolor{uniBlueEdge}{HTML}{3D72A4}
\definecolor{uniBlueText}{HTML}{1E4E79}
\definecolor{uniGreenFill}{HTML}{E1EFDA}
\definecolor{uniGreenEdge}{HTML}{588A4B}
\definecolor{uniGreenText}{HTML}{2F5E27}
\definecolor{uniPurpleFill}{HTML}{EBE2F5}
\definecolor{uniPurpleEdge}{HTML}{7D53AB}
\definecolor{uniPurpleText}{HTML}{563083}
\definecolor{uniGoldFill}{HTML}{FDF2CE}
\definecolor{uniGoldEdge}{HTML}{C49B2A}
\definecolor{uniGoldText}{HTML}{7D5B0F}
\definecolor{uniRoseFill}{HTML}{F5CCD0}
\definecolor{uniRoseSoft}{HTML}{FCE6E8}
\definecolor{uniRoseEdge}{HTML}{BE3E49}
\definecolor{uniRoseText}{HTML}{8F1F2B}
\definecolor{uniGrayFill}{HTML}{ECEFF2}
\definecolor{uniGrayEdge}{HTML}{7A8088}
\definecolor{uniDivider}{HTML}{C4CBD3}
\definecolor{uniArrow}{HTML}{7D848D}
\definecolor{uniText}{HTML}{2F343A}
\definecolor{uniMuted}{HTML}{666C75}
\renewcommand{\IEEEiedlistdecl}{\setlength{\IEEElabelindent}{0pt}}
\usepackage[hidelinks,unicode]{hyperref}
\newcolumntype{L}[1]{>{\raggedright\arraybackslash}p{#1}}
\newcolumntype{R}[1]{>{\raggedleft\arraybackslash}p{#1}}
\newcounter{policy}
\title{EventGate: Event-Triggered Refresh Scheduling for Live Counter-Strike Round-Win Probability Displays}
\hypersetup{pdftitle={EventGate: Event-Triggered Refresh Scheduling for Live Counter-Strike Round-Win Probability Displays}}
\author{Zhilei Qu, Yunchang Jiang, Beichen Ming, and Enyi Yao%
  \thanks{Enyi Yao is the corresponding author.}}
\hypersetup{pdfauthor={Zhilei Qu, Yunchang Jiang, Beichen Ming, Enyi Yao}}
\newcommand{\editionheader}{EventGate Preprint}

\begin{document}
\maketitle

\begin{abstract}
Live esports overlays carry the latest round-win probability forward between model calls. Fixed-period polling spends calls on quiet play and can still leave stale odds after a kill or bomb plant. We present \textsc{EventGate}, a causal scheduler that calls a frozen predictor to update the display when the scoreboard changes. To avoid selection bias from scoring only at refresh times, we evaluate every policy on a common last-observation-carried-forward (LOCF) clock across more than 2.3 million \emph{Counter-Strike} states. Our latency experiments suggest \(\Delta \lesssim T/2\) as a practical rule for the end-to-end trigger delay \(\Delta\) relative to the polling period \(T\). They also show that coalescing and fixed trailing deferral outperform cooldowns during multi-kill bursts. On the \emph{Counter-Strike 2} holdout, scoreboard gating makes 43.4\% fewer calls and lowers displayed log loss by 0.00893 nats relative to 10-second polling. In a separate comparison, event gating with a team-level model lowers loss by 8.29 millinats against polling a player-level model, 4.8\(\times\) the 1.73-millinat gain from upgrading the always-fresh predictor. Adding a uniform timeout, a cumulative team-health trigger, and low-clock polling removes 80.5\% of the 10-second timer's staleness error and reaches the empirical cost--accuracy frontier without a secondary model. On native 2 Hz \emph{Counter-Strike: Global Offensive} (CS:GO) feeds, scoreboard gating eliminates 95.3\% of always-fresh calls, incurs about 0.0032 nats more log loss than always-fresh inference, and reduces the micro-jitter share from 88.8\% to 10.4\%. The lower call rate yields an estimated 21.4\(\times\) concurrent-match capacity at fixed inference throughput.
\end{abstract}


\section{Introduction}\label{sec-intro}

A round of \emph{Counter-Strike 2} (CS2) or \emph{Counter-Strike: Global Offensive} (CS:GO) can spend much of its time in cautious positioning before an opening kill, an exchange of eliminations, or a bomb plant changes the situation in seconds.
Five attacking Terrorists (Ts) face five defending Counter-Terrorists (CTs).
The Ts win by eliminating all defenders or protecting a planted bomb until detonation.
The CTs win by eliminating all attackers before a plant, holding them off until the round clock expires, or defusing a planted bomb.
To track these shifts for viewers, live tournament broadcasts and spectator overlays display a live estimate of the \emph{round-win probability} \(p(t) \in (0,1)\), the probability that the CTs win the current round given the telemetry available at time \(t\) \cite{ref-1,ref-2,ref-7,ref-8}.

Esports forecasting studies have largely compared how well gradient-boosted trees, feed-forward networks, permutation-invariant set networks, and graph neural networks predict outcomes from individual game snapshots \cite{ref-1,ref-2,ref-3,ref-4,ref-5,ref-9,ref-10}. In a live broadcast, viewers see the last predicted value until the next refresh under the \emph{last-observation-carried-forward} (LOCF) convention \cite{ref-14}. Even with a trained predictor held fixed, the broadcast pipeline must decide when to recompute and publish that probability, a choice that has received far less study.

Live systems typically refresh on a fixed clock, calling the predictor every few seconds or at every telemetry tick. A kill or bomb plant between calls leaves viewers with pre-event odds until the next poll. Shortening the interval reduces that wait, but also makes minor positional changes move the win bar and sends more updates to viewers. The additional inference load matters for commercial feeds and tournament dashboards serving hundreds or thousands of concurrent matches, particularly when each call runs a wide attention or spatial model.

We propose \textsc{EventGate}, a causal refresh scheduler that uses a frozen predictor and triggers calls on observed eliminations and bomb plants. Health changes and a quiet-period timeout can trigger additional calls when the scoreboard stays unchanged, while burst-aware debouncing controls the timing of closely spaced refreshes.

\begin{itemize}
\item We design \textsc{EventGate} (\hyperref[sec-method]{Section III}), a causal refresh policy that combines scoreboard event detection with quiet-period timeouts, cumulative team-health triggers, and burst-aware debouncing using a single frozen predictor.
\item On the CS2 holdout, scoreboard gating makes 43.4\% fewer calls than 10-second polling while lowering displayed log loss. Across professional CS2 and CS:GO evaluations, we compare scheduling policies at fixed predictors and find single-model extensions on the empirical cost--accuracy frontier (\hyperref[sec-exp-b]{Section IV-B}).
\item On native 2 Hz CS:GO telemetry, measured crossovers suggest \(\Delta \lesssim T/2\) as a practical latency rule for competing with period-\(T\) polling. Coalescing and fixed trailing deferral outperform cooldowns during multi-kill bursts (\hyperref[sec-exp-c]{Section IV-C}).
\item We identify the post-event states that account for most periodic staleness error and show that scoring only at each policy's refresh ticks can reverse the comparison. In a separate architecture comparison, the loss gap between an event-gated team-level model and a periodically polled player-level model is 4.8\(\times\) the gain from upgrading the always-fresh predictor. We use measured inference throughput to estimate concurrent-match capacity (\hyperref[sec-exp-d]{Sections IV-D}--\hyperref[sec-exp-e]{IV-E}).
\end{itemize}

\section{Background and Related Work}\label{sec-related}

\subsection{Predicting Win Probability in Esports}

Hodge et al. formalized live win-probability forecasting for professional \emph{Dota 2} broadcasts \cite{ref-8}. For the same task at round scale in \emph{Counter-Strike}, early models used team summaries such as alive counts, health, equipment, and elapsed time. Xenopoulos et al. used gradient-boosted trees to value player actions through Win Probability Added (WPA), analyzed differences between professional and amateur matchmaking, and built the \emph{ggViz} system for probability-guided replay review \cite{ref-4,ref-6,ref-7}.

Later studies incorporated individual player positions and interactions. Xenopoulos and Silva used graph attention to represent player interactions and released the Esports Trajectory and Action dataset (ESTA), a public 2 Hz CS:GO replay dataset whose standard benchmark samples one random frame per round, where vector models led \cite{ref-5,ref-3}. In CS2, Szmida and Toka used temporal heterogeneous graph networks to attribute player credit \cite{ref-9}. Huang et al. compared classical, sequence, and graph models on per-second Inferno snapshots, where classical and graph models performed similarly \cite{ref-10}. \v{C}ech sampled kills, bomb plants, round starts, and quiet intervals at 10-second spacing to train XGBoost and feed-forward networks, which performed similarly \cite{ref-2}. Bishop's multi-map \emph{CS2RB} benchmark compared team-level XGBoost and multilayer perceptrons (MLPs) with permutation-invariant player models (Deep Sets and Set Transformer) on a five-second grid, with a small, consistent lead for the player models \cite{ref-1}.

These benchmarks compare predictors on sampled game states. We hold their published or replicated predictors fixed to isolate the deployment decision of when to refresh the displayed probability.

\subsection{Evaluating Live Predictions Over Time}

A live overlay communicates both the predicted outcome and its probability. We evaluate those probabilities with strictly proper scoring rules, including natural-log loss and the Brier score \cite{ref-17,ref-18}. Classification accuracy discards confidence, and the area under the receiver operating characteristic curve (ROC-AUC) is invariant to strictly increasing transformations of the scores. A model can therefore classify or rank states well while displaying poorly calibrated odds. Neural-network studies distinguish calibration diagnostics such as expected calibration error (ECE) from corrections such as temperature scaling, and esports forecasts can drift in calibration as the distribution of game states changes over time \cite{ref-22,ref-12}.

Live-sports studies motivate evaluating the entire displayed forecast path. Yeh et al. evaluated NBA forecasts with time-indexed calibration surfaces and paired loss differences \cite{ref-11}. Brill et al. showed that serial dependence within matches reduces the effective sample size and makes intervals that treat plays as independent too narrow, motivating match-level clustering \cite{ref-13}. Pipping-Gam\'{o}n and Wyner examined sequential calibration and the sensitivity of LOCF displays evaluated on a fixed clock in basketball and football \cite{ref-14}. Several esports benchmarks score only selected states, but event gating and periodic polling select different states for refresh. Scoring each policy only at its own refresh timestamps can reverse their ranking. We compare the probabilities that viewers see at every tick on a common LOCF clock.

\subsection{Event-Driven Updates in Real-Time Systems}

The choice of when to refresh also arises in remote estimation, where a receiver tracks a changing signal from intermittent updates. For a Wiener process observed over a channel with random delay, Sun et al. derived a threshold-based policy that lowers mean-squared reconstruction error at the same average sampling rate as periodic polling \cite{ref-15}. Delfani and Pappas analyzed adaptive and event-driven sampling for real-time monitoring under communication constraints \cite{ref-16}.

In a tactical esports broadcast, the displayed round-win probability can stay nearly flat during positioning and jump when the scoreboard changes. We evaluate the resulting display with binary log loss. Several scoreboard events can arrive in a sub-second exchange, so a scheduler must handle closely spaced kills causally and preserve the effect of trade kills on the next prediction. It must also limit small on-screen fluctuations and fit the inference capacity available to serve thousands of simultaneous matches.

\section{EventGate Design Methodology}\label{sec-method}

\subsection{System Overview and Display Formulation}

\begin{figure*}[!t]
\centering
\input{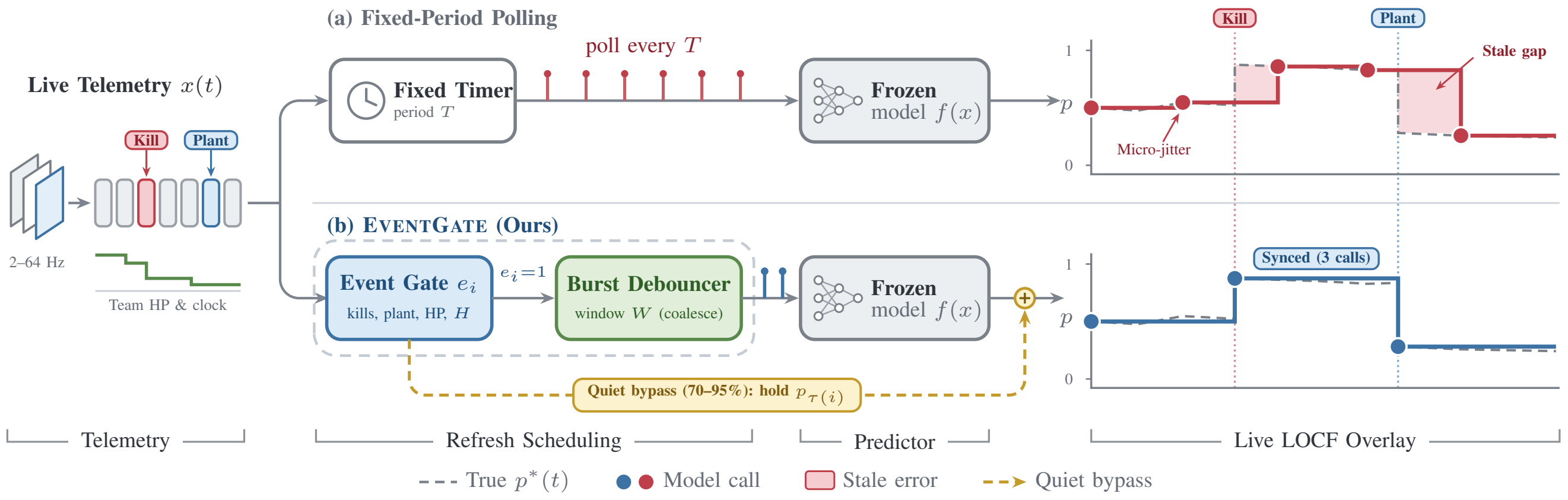}
\caption{Architecture and live overlay comparison between fixed-period polling (top) and \textsc{EventGate} (bottom). Both pipelines read the same telemetry stream \(x(t)\) and invoke the same frozen predictor \(f(x)\). Periodic polling fires on a fixed clock \(T\), producing quiet-period micro-jitter and shaded stale-error gaps after kills and bomb plants. \textsc{EventGate} routes quiet ticks along a bypass path, debounces combat bursts over window \(W\), and holds the previous probability until the predictor is called again.}
\label{fig-arch}
\end{figure*}

Fig.~\ref{fig-arch} shows two ways to schedule inference on the same live telemetry stream \(x(t)\) with the same frozen predictor \(f(x)\). In the top lane, a wall-clock timer calls the predictor every \(T\) seconds. In the bottom lane, \textsc{EventGate} uses a lightweight scoreboard event check before inference. Ticks that bypass the predictor keep the last probability on the LOCF overlay. The \emph{Burst Debouncer} controls when detected events call the predictor during sub-second exchanges, within the system's latency budget.

Consider a contiguous round segment observed at timestamps \(t_{0} < t_{1} < \ldots < t_{L-1}\) with fixed spacing \(\Delta t\) (5.0 s on CS2RB and 0.5 s on native 2 Hz ESTA). The outcome \(y \in \{0,1\}\) equals 1 for a CT win. At slot \(i\), a call to the frozen predictor gives the fresh probability \(p_i=f(x(t_i)) \in [0,1]\). A causal policy \(\pi\) sets the binary call decision \(c_i \in \{0,1\}\) using only information available through \(t_i\), with a required initialization call \(c_0=1\). The most recent call index \(\tau(i)\) determines both the LOCF display value and its age.
\begin{equation}
\begin{aligned}
p_{\mathrm{disp}}^{(\pi)}(i) &= p_{\tau(i)},\\
\tau(i) &= \max\{j \leq i : c_j = 1\},\\
\operatorname{age}^{(\pi)}(i) &= t_i - t_{\tau(i)}.
\end{aligned}
\label{eq:display}
\end{equation}

We score every schedule at the same live timestamps using Brier score \cite{ref-17} and natural-log loss in nats (one millinat, or mnat, equals \(10^{-3}\) nats). Following CS2RB \cite{ref-1}, we clip probabilities with \(\varepsilon=10^{-6}\).
\begin{equation}
\begin{aligned}
\ell(p,y) &= -[y\ln\tilde p + (1-y)\ln(1-\tilde p)],\\
\tilde p &= \operatorname{clip}(p,10^{-6},1-10^{-6}),\\
\operatorname{BS}(p,y) &= (\tilde p-y)^2.
\end{aligned}
\label{eq:loss}
\end{equation}
We also report displayed 10-bin ECE on \(p_{\mathrm{disp}}^{(\pi)}\), equal-round-weighted log loss, and the micro-jitter share, defined as the fraction of displayed updates with \(\vert\Delta p\vert<0.02\).

\subsection{Scoreboard Event Gating and Lightweight Extensions}

\begin{figure*}[!t]
\centering
\includegraphics[width=\linewidth]{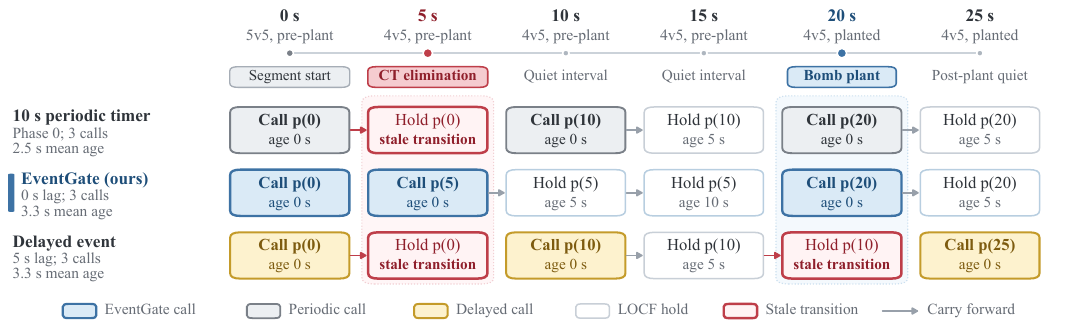}
\caption{Illustrative 25-second \emph{Counter-Strike} round segment under LOCF display evaluation. Shaded slots invoke the fixed predictor \(p(t)\); unshaded slots carry the previous prediction forward. Red borders mark slots in which the display still shows a pre-event probability after an elimination or bomb plant.}
\label{fig-schedule}
\end{figure*}

The scoreboard indicator \(e_i\) fires at segment start (\(e_0=1\)), when either team loses a player, and when the bomb is planted (Algorithm~\ref{algo-1}, item 1). The scoreboard event check reads the two alive counts and the bomb-plant flag without feature preprocessing or auxiliary inference. Fig.~\ref{fig-schedule} puts three policies on the same 25-second segment, each with three model calls. A 10-second timer leaves the pre-kill probability on screen after the CT elimination at 5 s. The figure also shows a gate delayed by 5 s. The on-time gate calls at the elimination and the bomb plant at 20 s, leaving intermediate ticks unrefreshed.

During a long standoff, accumulated damage or a dwindling clock can change the round outlook even if the alive counts and bomb status stay fixed. Algorithm~\ref{algo-1} defines three extensions that can be combined with scoreboard gating and use the same predictor.
\begin{enumerate}
\item The \emph{uniform quiet-period safety timeout} \(\pi_{\mathrm{to}}(H)\) forces a refresh when \(H\) seconds have elapsed since the last refresh (e.g., 20--30 s), capping display age with a single setting across round phases.
\item The \emph{cumulative team-health (HP) drop trigger} \(\pi_{\mathrm{hp}}(\Delta_{\mathrm{HP}})\) tracks total surviving team health \(H_i=\texttt{ct\_hp}_i+\texttt{t\_hp}_i\). It triggers when the drop since the last refresh reaches \(\Delta_{\mathrm{HP}}\) (e.g., 50 HP), capturing grenade and chip damage between kills.
\item The \emph{low-clock endgame trigger} \(\pi_{\mathrm{end}}\) fires on entry into the low-clock window, with 20 s left on the round clock before a plant or 15 s left on the bomb timer after a plant. It can also poll every 10 s while the window is active.
\end{enumerate}

We compare these rules with \emph{phase-aware dynamic timers} \(\pi_{\mathrm{phase}}\), which apply separate timeout caps in 5v5 openings, active combat, and low-clock endgames, and with \emph{two-model cascade gates} \(\pi_{\mathrm{casc}}(\delta)\). The cascade runs a lightweight aggregate predictor on every tick and calls the heavier player-level predictor when the absolute change in aggregate probability since the most recent player-level call exceeds \(\delta\). Algorithm~\ref{algo-1} specifies both baselines for the empirical comparison of display loss and call cost.

\begin{figure*}[!t]
\centering
\hrule height 0.8pt\vspace{2.5pt}
\refstepcounter{policy}\label{algo-1}
\noindent\parbox{\textwidth}{\footnotesize\textbf{Algorithm~\thepolicy. Causal Grid-Level Refresh Policies in \textsc{EventGate} (Segment Indices \(i = 0, \ldots, L-1\); Cadence \(\Delta t\))}}\vspace{2.5pt}
\hrule height 0.4pt\vspace{3pt}
\begin{minipage}{\textwidth}\footnotesize
\begin{enumerate}\setlength{\itemsep}{1.2pt}\setlength{\parskip}{0pt}\setlength{\topsep}{0pt}\setlength{\leftmargin}{1.4em}
\item \emph{Scoreboard event indicator.} Set \(e_{0}{=}1\). For \(i{\geq}1\), \(e_{i}{=}\mathbf{1}[\texttt{ct\_alive}_{i}{<}\texttt{ct\_alive}_{i-1} \lor \texttt{t\_alive}_{i}{<}\texttt{t\_alive}_{i-1} \lor (\texttt{planted}_{i}{=}1 \land \texttt{planted}_{i-1}{=}0)]\).
\item \emph{Periodic timer \(\pi_{\mathrm{per}}(T)\).} With step count \(m = T/\Delta t\) and validation-selected phase \(\phi \in \{0, \ldots, m-1\}\), set \(c_{0} = 1\) and \(c_{i} = \mathbf{1}[i \equiv \phi \pmod m]\).
\item \emph{Event gate \(\pi_{\mathrm{evt}}\) and uniform timeout \(\pi_{\mathrm{to}}(H)\).} Initialize \(c_{0} = 1\), \(\tau \gets 0\). For \(i \geq 1\), trigger \(c_{i} = 1\) if \(e_{i} = 1\) (or \(t_{i} - t_{\tau} \geq H\) for \(\pi_{\mathrm{to}}(H)\)); set \(\tau \gets i\) whenever \(c_{i} = 1\).
\item \emph{Delayed event \(\pi_{\mathrm{del}}(\Delta)\).} With lag \(d = \Delta/\Delta t\) slots, set \(c_{0} = 1\) and trigger \(c_{i} = 1\) when \(i \geq d\) and \(e_{i-d} = 1\) (end-of-segment drops optionally restored on earliest unused slots by \(\pi_{\mathrm{del}}^{\mathrm{wrap}}\)).
\item \emph{Health and clock triggers (\(\pi_{\mathrm{hp}}, \pi_{\mathrm{end}}, \pi_{\mathrm{rich}}\)).} Let \(H_{i} = \texttt{ct\_\allowbreak{}hp}_{i} + \texttt{t\_\allowbreak{}hp}_{i}\). Cumulative HP-drop \(\pi_{\mathrm{hp}}(\Delta_{\mathrm{HP}})\) fires when \(e_{i} = 1\) or \(H_{\tau} - H_{i} \geq \Delta_{\mathrm{HP}}\) (\(\Delta_{\mathrm{HP}} \in \{30, 50, 75, 100\}\)). Low-clock flag \(u_{i} = \mathbf{1}[(\texttt{planted}_{i} = 0 \land \texttt{elapsed\_\allowbreak{}s}_{i} \geq 95) \lor (\texttt{planted}_{i} = 1 \land \texttt{time\_\allowbreak{}since\_\allowbreak{}plant}_{i} \geq 25)]\) triggers on entry (\(\pi_{\mathrm{end}}\)) or polls every 10 s while \(u_{i} = 1\).
\item \emph{Phase-aware dynamic schedule (\(\pi_{\mathrm{phase}}\)).} Partition play into intact 5v5 opening (\(\texttt{ct\_\allowbreak{}alive} = \texttt{t\_\allowbreak{}alive} = 5 \land \texttt{planted} = 0\)), active combat/post-plant, and low-clock endgame (\(u_{i} = 1\)); fire when \(e_{i} = 1\) or \(t_{i} - t_{\tau}\) hits phase cap \(H_{\mathrm{open}} \in \{10, 15, 20\}\) s, \(H_{\mathrm{combat}} \in \{30, \infty\}\) s, or \(H_{\mathrm{end}} \in \{10, \infty\}\) s.
\item \emph{Lightweight cascade gate \(\pi_{\mathrm{casc}}(\delta)\).} Evaluate validation-selected aggregate model \(f_{\mathrm{agg}}\) on every slot \(i\) to obtain \(p_{\mathrm{agg}}(i)\); invoke heavy player model \(f_{\mathrm{player}}\) at \(c_{0} = 1\) and whenever \(\vert p_{\mathrm{agg}}(i) - p_{\mathrm{agg}}(\tau)\vert > \delta\) (plus \(e_{i} = 1\) for hybrid \(\pi_{\mathrm{casc}\lor\mathrm{evt}}(\delta)\)), with a separate threshold \(\delta^{*}\) selected on validation data for each map.
\item \emph{Deployable equal-budget \(k\)-slot blocks.} Partition \(i \geq 1\) into blocks \(B_{b} = \{1+bk, \ldots, (b+1)k\}\). On each complete block (\(\vert B_{b}\vert = k\)), event-or-deadline calls once at the earlier of the first observed event in the block and its validation-selected deadline \(d\); periodic calls once at validation slot \(\phi\).
\end{enumerate}
\end{minipage}\vspace{3pt}
\hrule height 0.8pt
\end{figure*}

\subsection{Pipeline Latency and Burst-Aware Debouncing}

A scoreboard event and its on-screen refresh can be separated by telemetry ingestion, packet buffering, inference, and rendering. We represent this end-to-end lag by \(\Delta\) using the delayed policy \(\pi_{\mathrm{del}}(\Delta)\) in Algorithm~\ref{algo-1}. The bottom row of Fig.~\ref{fig-schedule} illustrates a transition whose displayed probability stays stale during the delay. If event times are uniform within a polling interval, a period-\(T\) timer waits \(T/2\) on average after an event. We measure the crossover \(\Delta^*_T\) at which the delayed gate and the timer have equal displayed log loss.

\begin{figure*}[!t]
\centering
\input{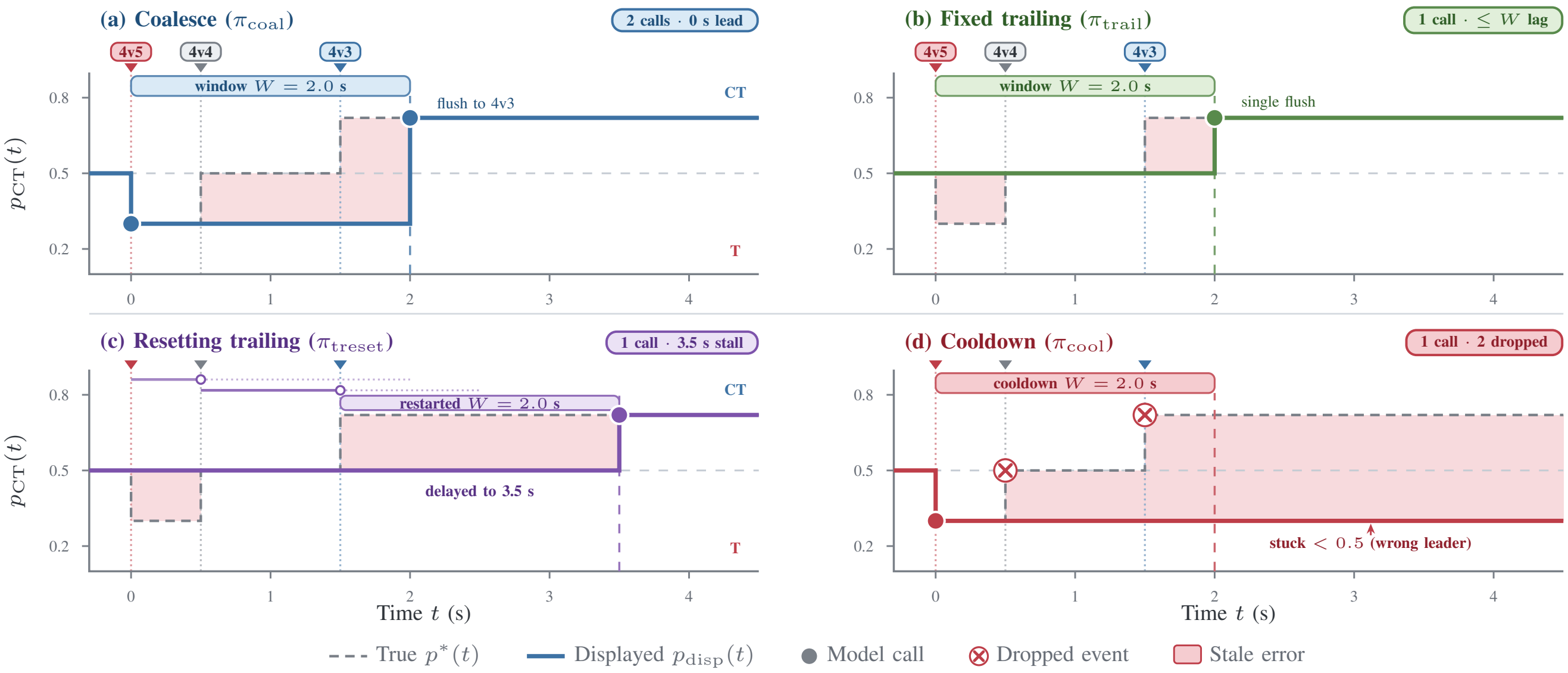}
\caption{Displayed CT win probability \(p_{\mathrm{disp}}(t)\) and illustrative reference probability \(p^{*}(t)\) across the four causal debounce filters (Algorithm~\ref{algo-2}, \(W = 2.0\) s) during a three-kill exchange (\(5\mathrm{v}5 \to 4\mathrm{v}5 \to 4\mathrm{v}4 \to 4\mathrm{v}3\) in 1.5 s). (a) Coalescing updates at \(t = 0\) s and flushes to 4v3 at \(t = W\). (b) Fixed trailing deferral uses one call at \(t = W\) after a delay bounded by the window length. (c) Resetting trailing debounce restarts its timer on each kill, delaying sync to 3.5 s. (d) Refractory cooldown drops the second and third kills, leaving the display stuck below 0.5 while CTs lead.}
\label{fig-debounce}
\end{figure*}

On feeds sampled at 2 Hz or faster, trigger delays also matter when several eliminations arrive within one or two seconds. A broadcast graphics engine or a rate-limited odds service may group such triggers within a debounce window \(W\) to avoid repeated refreshes. Algorithm~\ref{algo-2} defines four causal policies. Fig.~\ref{fig-debounce} illustrates their output for \(W=2.0\) s over three kills in 1.5 s, from \(5\mathrm{v}5\) through \(4\mathrm{v}5\) and \(4\mathrm{v}4\) to \(4\mathrm{v}3\).

In Fig.~\ref{fig-debounce}, \emph{leading-plus-trailing coalescing} (\(\pi_{\mathrm{coal}}\)) refreshes immediately on the first kill and calls once more at \(t=W\) to incorporate the other two eliminations. \emph{Fixed-window trailing deferral} (\(\pi_{\mathrm{trail}}\)) makes only the trailing call and accepts up to \(W\) seconds of lag. \emph{Resetting trailing debounce} (\(\pi_{\mathrm{treset}}\)) restarts the window on each kill, postponing the update until 3.5 s in this exchange. \emph{Refractory cooldown} (\(\pi_{\mathrm{cool}}\)) ignores both subsequent triggers without a trailing call, leaving the displayed \(4\mathrm{v}5\) odds favoring the wrong team until another trigger or the round ends.

\begin{figure}[!t]
\centering
\hrule height 0.8pt\vspace{2.5pt}
\refstepcounter{policy}\label{algo-2}
\noindent\parbox{\columnwidth}{\footnotesize\textbf{Algorithm~\thepolicy. Causal Debounce Filters on Native 2 Hz Telemetry (\(W \in \{0.5, 1.0, 1.5, 2.0, 3.0, 5.0\}\) s)}}\vspace{2.5pt}
\hrule height 0.4pt\vspace{3pt}
\begin{minipage}{\columnwidth}\footnotesize
\begin{enumerate}\setlength{\itemsep}{1.4pt}\setlength{\parskip}{0pt}\setlength{\topsep}{0pt}\setlength{\leftmargin}{1.4em}
\item \emph{Leading-plus-trailing coalescing \(\pi_{\mathrm{coal}}(W)\).} On the first event \(e_{i} = 1\) when idle, evaluate immediately (0 s leading lag) and open a busy window ending at \(t_{\mathrm{end}} = t_{i} + W\). Any events in \((t_{i}, t_{\mathrm{end}}]\) set \texttt{pending} without calling the model; at \(t_{\mathrm{end}}\) (or segment end), if \texttt{pending} is true, run one trailing flush and reset.
\item \emph{Fixed-window trailing deferral \(\pi_{\mathrm{trail}}(W)\).} On the first event \(e_{i} = 1\) with no active timer, schedule one evaluation at \(t_{\mathrm{fire}} = \min(t_{i} + W, t_{L-1})\); absorb subsequent events before \(t_{\mathrm{fire}}\).
\item \emph{Resetting trailing debounce \(\pi_{\mathrm{treset}}(W)\).} Identical to \(\pi_{\mathrm{trail}}(W)\), except every event \(j\) arriving before \(t_{\mathrm{fire}}\) extends \(t_{\mathrm{fire}} \gets \min(t_{j} + W, t_{L-1})\).
\item \emph{Refractory cooldown (drop) \(\pi_{\mathrm{cool}}(W)\).} Evaluate on \(e_{i} = 1\) only if \(t_{i} - t_{\tau} \geq W\); drop all events inside \(W\) seconds of the last evaluation with no trailing flush.
\end{enumerate}
\end{minipage}\vspace{3pt}
\hrule height 0.8pt
\end{figure}

\subsection{Continuous Display Evaluation and Causal Controls}

We score the probabilities viewers see over the full LOCF display clock for every policy (Eqs.~\ref{eq:display}--\ref{eq:loss}). Event gating tends to refresh immediately after uncertain transitions such as kills and bomb plants, while periodic polling also samples calmer states, including rounds whose outcomes are closer to settled. Scoring only at each policy's own calls therefore compares different parts of the round and can penalize the scheduler for responding to events.

We use two equal-budget controls to assess the value of event alignment while accounting for call counts, burstiness, and forecast age.
\begin{itemize}
\item The retrospective \emph{exact-age yoked swap} reassigns complete schedules among equal-length segments on the same map. This retains the schedule's call count, spacing, and every bin of the forecast-age histogram while breaking its alignment with the original events. The swap uses completed segments.
\item The deployable \emph{equal-budget \(k\)-slot block} design assigns one call per complete nonoverlapping block (Algorithm~\ref{algo-1}, item 8). The event-or-deadline scheduler fires on the first observed event before its deadline and otherwise fires at the deadline. We compare it with validation-selected periodic phases, age-matched placebos, and uniform random timing under the same per-block call budget.
\end{itemize}

\section{Experimental Results and Analysis}\label{sec-exp}

\subsection{Experimental Setup}

\paragraph{Datasets and Chronological Splits}
We report nine evaluations on two public corpora of professional matches, CS2RB v1.0 (CS2, 2026) \cite{ref-1} and ESTA (CS:GO, 2021--2022) \cite{ref-3}. Each split assigns whole HLTV matches to training, validation, or evaluation. Some evaluations reuse matches at different scoring cadences (supplementary Table~S1). The primary CS2RB holdout comprises 1,536 later matches on six active tournament maps, with 68,348 rounds and 1,192,077 five-second states. We also evaluate the original test split (1,048 matches and 711,651 states on seven maps) and a local Inferno refit (80 matches and 32,415 states).

We retain live states with at least one CT alive and an elapsed clock below 115 s before a plant or 40 s after a plant. Gaps and clock resets start a new segment. For the trigger extensions, we join team health and time since the bomb plant by recording, round, and observation time in each of the 13 map files. ESTA's native 2 Hz resolution (\(\Delta t=0.5\) s) supports replication on a five-second grid and evaluation at native resolution. Its 211 out-of-sample matches contain 6,358 rounds and 1,133,411 native frames, including a chronological subset of 58 matches after the validation cutoff (1,815 rounds and 325,032 frames).

\paragraph{Fixed Forecast Models}
Each scheduling comparison evaluates a frozen predictor. For CS2RB we use published predictions from all 336 checkpoints (seven maps, three training scales of 20\%, 50\%, and 100\%, four architectures, and four seeds), together with publisher-tuned XGBoost and MLP models \cite{ref-1}. XGBoost \cite{ref-19} and MLP use 28 team-level features. Deep Sets \cite{ref-20} and Set Transformer \cite{ref-21} additionally use \(10\times10\) spatial player tokens. For CS2 model-size comparisons and native 2 Hz ESTA evaluation, we implement Bishop's predictors \cite{ref-1}, \v{C}ech's feed-forward network (FFN) \cite{ref-2}, and Xenopoulos and Silva's token-only DeepSet \cite{ref-3}. Repeated training of the 16 ESTA reference fits reproduces the saved validation and test predictions exactly. Table~S2 reports calibration, and Appendix~A and Table~A-I specify features and model settings.

\paragraph{Study Design, Statistical Inference, and Hardware}
We specified five contrasts and their practical margins before evaluating later CS2RB matches. Forecast models, timer phases, and the thresholds for the separate cascade comparison were selected on validation data. We use a paired bootstrap of whole HLTV matches, pooling losses and counts within each draw to retain within-match dependence \cite{ref-13}. The primary display comparison uses 10,000 draws for its 95\% interval. The five prespecified contrasts use 20,000 draws and Bonferroni-adjusted 99\% intervals (Table~S5). Following CS2RB's convention, we average per-seed log losses to represent deployment of one checkpoint. Section~\hyperref[sec-exp-d]{IV-D} checks the comparison under ensembling.

We benchmark inference on an idle Linux workstation with an AMD Ryzen 7 9800X3D CPU and an NVIDIA RTX 5070 GPU. After warm-up, we time 10--300 runs per configuration. GPU timings include transfers in both directions.

\begin{figure*}[!t]
\centering
\includegraphics[width=\linewidth]{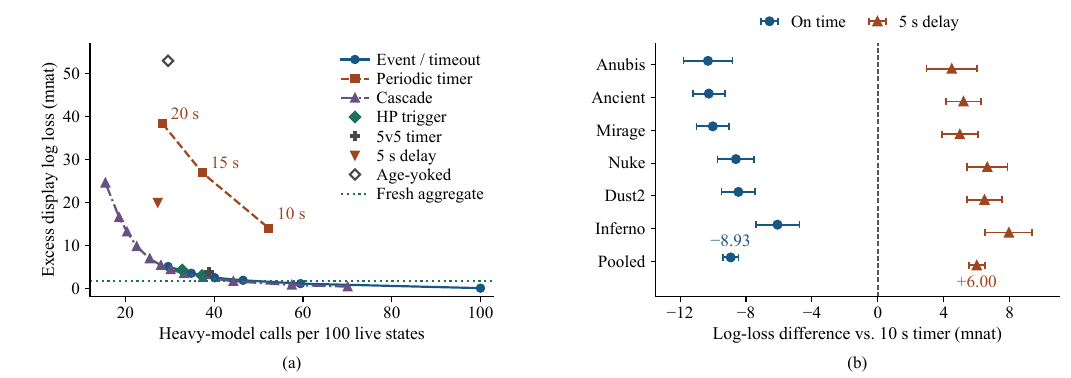}
\caption{Primary CS2RB later holdout results (1,536 matches; 1,192,077 five-second states). (a) Cost-accuracy Pareto frontier comparing fixed periodic timers, single-model \textsc{EventGate} variants (event, HP, timeout), 5v5 phase timers, two-model cascade gating (which also executes the aggregate model on 100\% of snapshots), always-fresh aggregate display, 5 s delayed event signaling, and exact-age yoked controls. (b) Per-map 95\% match-bootstrap CIs relative to the 10-second timer: on-time \textsc{EventGate} improves all 6/6 maps (\(-6.09\) to \(-10.31\) mnat), whereas a single 5-second delay reverses all 6/6 maps (+4.48 to +7.95 mnat).}
\label{fig-holdout}
\end{figure*}

\subsection{Main Performance and Cost-Accuracy Frontier}\label{sec-exp-b}

\begin{table}[!t]
\caption{\textsc{EventGate} vs. Validation-Selected 10-Second Periodic Timer Across Primary Cohorts}
\label{tab:primary}
\centering\footnotesize
\setlength{\tabcolsep}{2.5pt}
\begin{tabular*}{\columnwidth}{@{\extracolsep{\fill}}lrrr@{}}
\toprule
Cohort (matches) & Calls Saved & \(\Delta\) LL (nats) & 95\% CI \\
\midrule
CS2RB later (1,536) & 43.4\% & \textminus{}0.00893 & [\textminus{}0.00940, \textminus{}0.00846] \\
CS2RB original (1,048) & 43.6\% & \textminus{}0.00869 & [\textminus{}0.00927, \textminus{}0.00810] \\
ESTA 2 Hz post-val. (58) & 25.3\% & \textminus{}0.02110 & [\textminus{}0.02399, \textminus{}0.01811] \\
ESTA 2 Hz disjoint (211) & 23.4\% & \textminus{}0.02079 & [\textminus{}0.02242, \textminus{}0.01915] \\
\bottomrule
\end{tabular*}
\par\smallskip
\begin{minipage}{\columnwidth}\footnotesize
Differences are \textsc{EventGate} minus 10 s timer in nats (negative favors \textsc{EventGate}). Calls Saved reports call reduction relative to 10 s polling. The 58 post-validation matches are a chronological subset of the 211 disjoint matches. Full nine-cohort metrics appear in Table~S3.
\end{minipage}
\end{table}

\begin{table}[!t]
\caption{Representative Refresh Policies on CS2RB Later Holdout (1,192,077 Five-Second States)}
\label{tab:frontier}
\centering\footnotesize
\setlength{\tabcolsep}{2.5pt}
\begin{tabular*}{\columnwidth}{@{\extracolsep{\fill}}lrrrr@{}}
\toprule
Refresh Policy & Calls & Disp. LL & vs. 10 s & ECE \\
\midrule
Always-fresh (upper bound) & 100.0\% & 0.45124 & \textminus{}13.96 & 0.0027 \\
10 s periodic timer & 52.3\% & 0.46519 & 0.00 & 0.0029 \\
20 s periodic timer & 28.4\% & 0.48956 & +24.37 & 0.0043 \\
\midrule
\textbf{\textsc{EventGate} (scoreboard)} & \textbf{29.6\%} & \textbf{0.45627} & \textbf{\textminus{}8.93} & \textbf{0.0043} \\
Event + 30 s timeout & 34.8\% & 0.45470 & \textminus{}10.49 & 0.0035 \\
Event + HP \(\geq\) 50 + 30 s timeout & 37.3\% & 0.45419 & \textminus{}11.00 & 0.0037 \\
Event + HP + 10 s end. + 30 s to. & 39.7\% & 0.45396 & \textminus{}11.23 & 0.0036 \\
\midrule
Phase: 5v5 15 s poll + event & 38.8\% & 0.45499 & \textminus{}10.20 & 0.0035 \\
Cascade (rate-matched)\(\dagger\) & 29.7\% & 0.45574 & \textminus{}9.45 & 0.0059 \\
Always-fresh aggregate\(\dagger\) & 0.0\% & 0.45296 & \textminus{}12.23 & 0.0057 \\
\bottomrule
\end{tabular*}
\par\smallskip
\begin{minipage}{\columnwidth}\footnotesize
Calls report percentage of live states invoking the player-level model. ``vs. 10 s'' is paired display log-loss difference in millinats (mnat). \(\dagger\)Requires running the aggregate model on 100\% of live states. Complete policy sweep in Table~S8.
\end{minipage}
\end{table}

Table~\ref{tab:primary}, Table~\ref{tab:frontier}, and Fig.~\ref{fig-holdout}(a) compare call counts and loss on CS2RB and native 2 Hz ESTA. All nine cohorts appear in Table~S3 and Fig.~S1(b). Display loss rises as polling slows from 10 s to 20 s, while \textsc{EventGate} reaches the empirical cost--accuracy frontier.

On the later CS2RB holdout, pure scoreboard gating makes 43.4\% fewer calls than 10-second polling (call ratio 0.5660) and lowers displayed log loss by 0.00893 nats (Table~\ref{tab:primary}). It uses 70.4\% fewer calls than always-fresh inference and removes 64.0\% of the 10-second timer's excess loss above always-fresh inference (Table~\ref{tab:frontier}). Its forecasts are 11.7 s older on average than those from the 10-second timer (14.1 s vs.\ 2.4 s). Brier score falls by 0.00341, and equal-round-weighted log loss falls by 0.01079 nats (Table~S3).

All nine evaluations favor scoreboard gating in their displayed log loss point estimates. The 95\% confidence intervals for the two 27-match evaluations on five-second temporal test grids cross zero (Table~S3). On native 2 Hz CS:GO telemetry, where triggers can fire on the 0.5 s grid, the gain over 10-second polling is 0.02079 nats across 211 disjoint matches and 0.02110 nats on the post-validation subset. Relative to 2 Hz always-fresh inference (0.46536 nats), scoreboard gating (0.46857 nats) eliminates 95.3\% of calls with a loss increase of about 0.0032 nats. It also improves on 5-second polling by 8.43 mnat with 58.2\% fewer calls (Table~S7).

On-time event gating lowers loss on every CS2RB holdout map by 6.09--10.31 mnat while cutting calls by 40.1\%--47.2\% (Fig.~\ref{fig-holdout}(b), Table~S4). A 5-second trigger delay reverses the comparison on all six maps, increasing loss by 4.48--7.95 mnat and by 6.00 mnat pooled. Restoring end-of-segment calls in a budget-preserving control still leaves a 5.80 mnat penalty, indicating that delay accounts for the reversal. The reversal holds across maps on the original test split, and the Bonferroni-adjusted 99\% intervals clear the practical thresholds for all four prespecified scheduling contrasts. The fifth comparison, for the player model on matched quiet intervals, has a negative interval (\([-2.69,-0.54]\) mnat) that crosses the practical threshold of \(-1.00\) mnat (Table~S5).

Health and clock triggers improve the single-model frontier (Table~\ref{tab:frontier}, Fig.~\ref{fig-holdout}(a), Table~S8). A cumulative drop of at least 50 HP captures grenade and chip damage between kills, lowering loss by 0.82 mnat on CS2RB and by 0.56--0.98 mnat on 2 Hz ESTA for roughly 3 percentage points more calls. Combining it with scoreboard gating, a 30 s timeout, and 10 s low-clock polling reaches 0.45396 nats with calls on 39.7\% of ticks and removes 80.5\% of 10-second polling's staleness error on CS2RB. On the same holdout, a single 30 s timeout gives 0.45470 nats with calls on 34.8\% of ticks, improving on 15 s polling limited to intact 5v5 openings (0.45499 nats with calls on 38.8\% of ticks). Extended quiet spans also occur in mid-round lurks and post-plant fakes.

On native 2 Hz ESTA, pure gating beats the validation-matched cascade by 2.19 mnat on Set Transformer and 1.72 mnat on Deep Sets. On CS2RB, the rate-matched cascade improves aggregate loss by 0.52 mnat over pure gating while running the aggregate predictor on every tick. It incurs 4.56 mnat more loss on scoreboard transitions and 3.63 mnat more post-plant, consistent with the aggregate gate under-reacting when a kill alters positioning (Fig.~S1(a)). If aggregate inference already runs on every tick, directly displaying its always-fresh prediction beats pure cascade gating until the cascade calls the heavier model on more than 44\% of ticks (dotted line, Fig.~\ref{fig-holdout}(a)).

\begin{figure*}[!t]
\centering
\includegraphics[width=\linewidth]{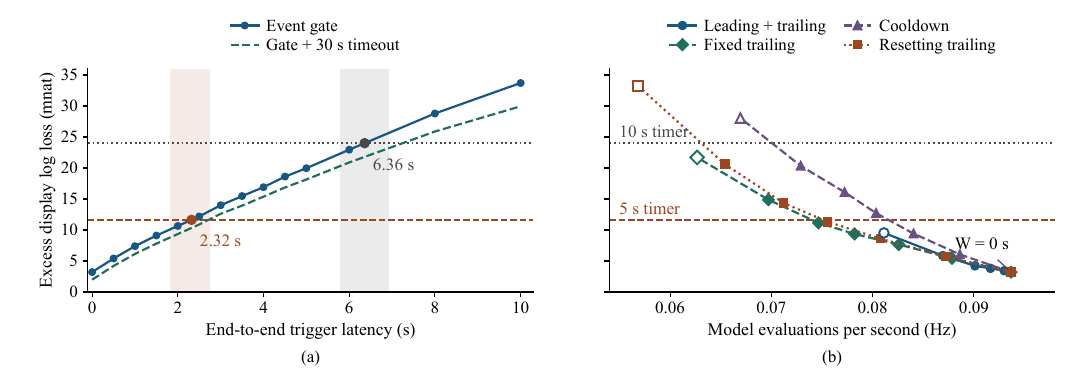}
\caption{Native 2 Hz ESTA latency and debounce analysis (211 disjoint matches; 1,133,411 native 0.5 s frames; Set Transformer). (a) Excess display log loss over 2 Hz always-fresh inference vs. end-to-end trigger latency \(\Delta\), locating bootstrapped crossover thresholds \(\Delta^{*}_{5\mathrm{s}} = 2.32\) s and \(\Delta^{*}_{10\mathrm{s}} = 6.36\) s against 5 s and 10 s timers (shaded bands: 95\% match-bootstrap CIs). (b) Cost-accuracy Pareto curves across debounce windows \(W \in [0, 5]\) s (open markers: \(W = 5\) s): coalescing limits excess loss at short windows. At 5 s, fixed trailing deferral uses fewer calls than refractory cooldown and yields lower loss, while resetting the trailing timer saves the most calls at the highest loss.}
\label{fig-latency}
\end{figure*}

\subsection{Real-Time Latency Budgets and Multi-Kill Debouncing}\label{sec-exp-c}

We swept trigger delays \(\Delta\) from 0 to 10 s on native 2 Hz ESTA to locate the crossovers suggested by the CS2RB delay reversal in Fig.~\ref{fig-holdout}(b). Excess displayed log loss rises nearly linearly with delay (Fig.~\ref{fig-latency}(a)). Pure \textsc{EventGate} matches 5-second polling at 2.32 s (95\% CI [1.82, 2.75] s) and 10-second polling at 6.36 s ([5.79, 6.92] s). A 30-second quiet-period timeout extends the respective crossovers to 2.72 s and 7.25 s. The crossovers change little on the 58 post-validation matches or with the hybrid Deep Sets and \v{C}ech FFN predictors (Table~S6).

The measured crossovers for pure gating span \(0.46\,T\) to \(0.64\,T\). This suggests \(\Delta\lesssim T/2\) as a practical latency target, consistent with the mean wait of a period-\(T\) timer when events arrive uniformly within its interval. On CS2RB, five-second archive slots already contribute roughly 2.5 s of mean lag under the same approximation. Adding one slot raises the estimated mean lag to 7.5 s, beyond the 6.36 s crossover measured against 10-second polling on ESTA. This is consistent with the reversal observed on all six CS2RB holdout maps.

On native 2 Hz ESTA, 20.3\% of combat events are followed by another within 1 s, 35.3\% within 2 s, and 57.4\% within 5 s. Unthrottled gating averages 0.0937 calls/s, 95.3\% below always-fresh inference and 58.2\% below 5-second polling. Fig.~\ref{fig-latency}(b) and Table~S7 compare four ways to reduce calls further. Unless a timer is named, call and loss changes below are relative to unthrottled gating.
\begin{itemize}
\item Leading-plus-trailing coalescing responds to the opening kill immediately and adds at most 1.01 mnat with a 1--2 s window. At \(W=5\) s it uses 13.4\% fewer calls and retains a 14.47-mnat advantage over 10-second polling.
\item Fixed-window trailing deferral saves 11.8\% of calls at \(W=1\) s with 4.45 mnat of added loss. At \(W=2\) s it saves 20.3\% with 7.94 mnat of added loss, retaining a 12.85-mnat advantage over 10-second polling.
\item Refractory cooldown is Pareto-dominated for all tested windows \(W\geq1\) s. It drops triggers during a trade and can leave stale odds on screen. At \(W=5\) s the loss rises by 24.84 mnat, leaving it 4.04 mnat behind 10-second polling.
\item Resetting trailing debounce postpones updates as a skirmish continues. At \(W=5\) s it trails 10-second polling by 9.23 mnat.
\end{itemize}
These rankings hold with Deep Sets, on the 58 post-validation matches, and with a 30 s timeout.

\begin{figure*}[!t]
\centering
\includegraphics[width=\linewidth]{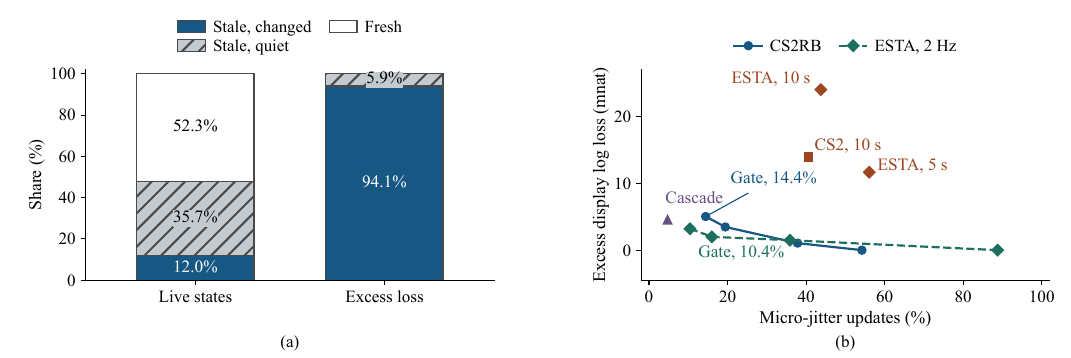}
\caption{Staleness mechanism and broadcast visual stability. (a) Staleness decomposition under the 10-second periodic timer on CS2RB holdout: the 12.0\% of states left stale after a scoreboard change produce 94.1\% of total excess loss at 47.5\(\times\) the excess loss per quiet stale state. On native 2 Hz ESTA, post-event states account for 96.1\%--97.6\% of excess loss. (b) Broadcast display stability plotting micro-jitter share (\% of updates with \(\vert\Delta p\vert < 0.02\)) against excess display log loss on CS2RB (blue) and native 2 Hz ESTA (teal): \textsc{EventGate} occupies the lower-left frontier with both minimal jitter and low excess loss.}
\label{fig-mechanism}
\end{figure*}

\subsection{Why EventGate Works: Staleness, Stability, and Controls}\label{sec-exp-d}

\paragraph{Resolving the Forecast-Age Paradox}
Displayed loss depends on which game states a forecast is carried across. On CS2RB, 10-second polling gives a mean forecast age of 2.4 s, versus 14.1 s for \textsc{EventGate}, yet the timer has higher displayed log loss. Under polling, 52.3\% of states are fresh and incur zero excess loss, and 35.7\% retain a prediction with an unchanged scoreboard, incurring 2.31 mnat of excess loss per state and accounting for 5.9\% of total excess loss over always-fresh inference. The remaining 12.0\% retain a prediction after an elimination or plant. These states incur 109.62 mnat of excess loss per state, 47.5\(\times\) the unchanged-scoreboard rate, and contribute 94.1\% of total excess loss (95\% CI [93.6\%, 94.7\%], Fig.~\ref{fig-mechanism}(a)). On native 2 Hz CS:GO, stale post-event states account for 96.1\% of excess loss under 5-second polling (a 160\(\times\) per-state rate gap) and 97.6\% under 10-second polling. On CS2RB, the alive-count trigger alone captures 98.3\% of the gain over round-start-only scoring and beats 10-second polling by 6.00 mnat. Adding bomb plants lowers loss by a further 2.93 mnat for 2.1 percentage points more calls.

\paragraph{Broadcast Visual Stability, Calibration, and Ensembling}
On native 2 Hz ESTA, always-fresh inference averages 73.2 display updates per segment, with 88.8\% of updates below the 0.02 micro-jitter threshold. Five-second polling yields a 56.1\% micro-jitter share. \textsc{EventGate} lowers the share to 10.4\%, an 8.5\(\times\) reduction from always-fresh inference, with 2.48 updates per segment on average and a mean jump of 0.148 (Fig.~\ref{fig-mechanism}(b)). On five-second CS2RB grids, the shares are 54.2\% for always-fresh inference, 40.6\% for 10-second polling, 14.4\% for scoreboard gating, and 19.4\% for gating with a 30 s timeout. Displayed 10-bin ECE stays below 0.45\% for the scoreboard, health, and timeout policies. It reaches 1.63\% for loose cascade thresholds that suppress gradual drift with the clock (Table~\ref{tab:frontier}, Table~S8). Averaging probabilities across four seeds lowers log loss by about 1.51 mnat, consistent with Jensen's inequality, and preserves the 0.00893 nats scheduling advantage to four decimal places.

\begin{figure*}[!t]
\centering
\includegraphics[width=\linewidth]{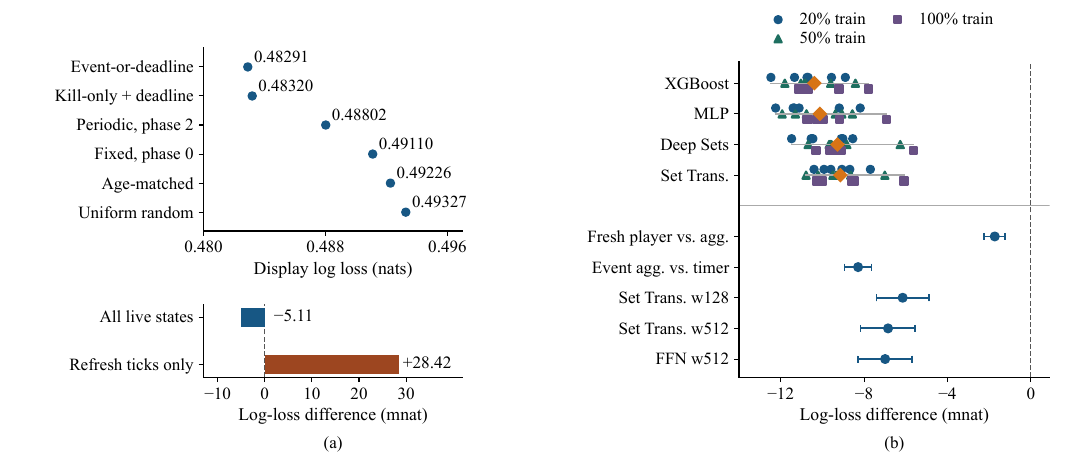}
\caption{Causal controls, selection bias, and model invariance on CS2RB later holdout. (a) Complete 3-slot equal-budget block comparisons (one call per 15 s block; 351,931 blocks). The paired difference changes from \(-5.11\) mnat on the common display clock to +28.42 mnat on policy-specific refresh ticks. (b) All 72 fixed architecture \(\times\) map \(\times\) training-scale cells (\(-12.47\) to \(-5.61\) mnat; orange diamonds: architecture means), cross-architecture event-aggregate vs. 10 s periodic-player comparison (\(-8.29\) mnat, 4.8\(\times\) the magnitude of the \(-1.73\) mnat architecture gap under always-fresh inference), and Inferno width scaling up to 4.29M parameters.}
\label{fig-controls}
\end{figure*}

\paragraph{Causal Controls and Refresh-Tick Selection Bias}
Swapping complete schedules among equal-length segments on the same map preserves the call count (352,897) and every five-second bin of the forecast-age histogram, yet raises displayed log loss by 47.94 mnat (Fig.~\ref{fig-controls}(a), Table~S9, diamond in Fig.~\ref{fig-holdout}(a)). Circularly rotating schedules raises loss by 67.57 mnat. In the causal control with one call per 15 s block (351,931 three-slot blocks), event-or-deadline reaches 0.48291 nats and beats the validation-selected periodic phase 2 (0.48802 nats) by 5.11 mnat (95\% CI [4.38, 5.87] mnat), age-matched placebos by 9.35 mnat, and uniform random timing by 10.36 mnat. The comparison replicates for \(k\in\{2,3,4\}\), on the CS2RB original test split, and on hybrid CS:GO telemetry.

Scoring those same 351,931 calls only at each policy's refresh times changes the event-minus-periodic difference from \(-5.11\) to \(+28.42\) mnat, a swing of 33.5 mnat between scoring protocols (Fig.~\ref{fig-controls}(a), bottom). The original test split also reverses, from \(-4.90\) mnat on the common clock to \(+28.33\) mnat at refresh times. Event calls concentrate on high-uncertainty moments after kills and plants, while periodic calls more often reach nearly decided states. The common LOCF clock includes the loss viewers incur between calls.

\subsection{Model Invariance, Serving Throughput, and Generality}\label{sec-exp-e}

\paragraph{Architecture, Scale, and Capacity Invariance}
Holding the predictor fixed within each comparison, event gating lowers displayed log loss in all 72 architecture--map--training-scale combinations on the CS2RB holdout (by 5.61--12.47 mnat) and all 84 combinations on the original test (Fig.~\ref{fig-controls}(b) and Table~S9). On the original test, it improves on a 10-second timer whose phase was selected with hindsight by 8.31--9.19 mnat across selected player-level and publisher-tuned XGBoost and multilayer perceptron models. The advantage of on-time gating and the reversal with a 5-second delay both persist on the full Inferno split as model size increases 49-fold to 4.29 million parameters (Set Transformer w512), with training horizons up to 80 epochs.

On the CS2RB holdout, an event-gated team-level predictor scores 0.45691 nats with 43.4\% fewer calls than a player-level Set Transformer polled every 10 seconds, which scores 0.46519 nats. The resulting 8.29-mnat loss reduction (interval 7.64--8.95 mnat) is 4.8 times the 1.73-mnat reduction from switching from the team-level predictor to the player-level predictor when both run at every tick (Fig.~\ref{fig-controls}(b), lower panel). Under equal call budgets in three-slot blocks, event gating with the team-level predictor still lowers loss by 3.34 mnat relative to periodic calls to the player-level predictor.

\begin{table}[!t]
\caption{Uncontended Inference Latency and Estimated Concurrent-Match Capacity at 2 Hz (Full Benchmark in Table~S10)}
\label{tab:hardware}
\centering\scriptsize
\setlength{\tabcolsep}{2.5pt}
\begin{tabular*}{\columnwidth}{@{\extracolsep{\fill}}llrrr@{}}
\toprule
Model (size) & HW, \(B\) & ms/st & Est. Fresh & Est. Gate \\
\midrule
XGBoost (120 tr.) & 1 CPU, 1 & 0.0440 & 11,362 & \textbf{242,617} \\
ST w64 (88K) & 1 CPU, 1 & 0.1121 & 4,461 & \textbf{95,264} \\
ST w512 (4.3M) & 1 CPU, 256 & 0.7187 & 696 & \textbf{14,854} \\
ST w1024 (17M) & 1 CPU, 256 & 2.7153 & 184 & \textbf{3,932} \\
FFN w1024 (2.2M) & GPU, 2048 & 0.0004 & 1,127,033 & \textbf{24,065,455} \\
ST w1024 (17M) & GPU, 2048 & 0.0251 & 19,905 & \textbf{425,029} \\
\bottomrule
\end{tabular*}
\par\smallskip
\begin{minipage}{\columnwidth}\footnotesize
ST = Set Transformer; FFN = \v{C}ech FFN; CPU = 1 thread of AMD Ryzen 7 9800X3D; GPU = NVIDIA RTX 5070 (including CUDA transfers). The isolated scoreboard check averaged 14.4 ns on an unchanged state. Estimated capacity equals measured throughput divided by mean call rate (2.00 Hz fresh vs. 0.0937 Hz unthrottled 2 Hz gate; 21.4\(\times\) gain).
\end{minipage}
\end{table}

\paragraph{Hardware Serving Throughput}
Across 100,000 checks of the same three scoreboard fields (5v5, bomb unplanted), the scoreboard event check averages 14.4 ns per check on one CPU thread. This check alone is more than 1,500\(\times\) faster than width-64 \v{C}ech FFN inference and about 7,700\(\times\) faster than width-64 Set Transformer inference. To estimate concurrent-match capacity, we divide measured, uncontended inference throughput by the mean calls per second per match (Table~\ref{tab:hardware} and Table~S10). At fixed throughput, reducing the call rate from 2.00 to 0.0937 calls/s yields an estimated 21.4\(\times\) as many concurrent matches. For the width-512 Set Transformer on one CPU thread, that corresponds to 696 versus 14,854 matches. For the width-1,024 Set Transformer with 17 million parameters, it corresponds to 184 versus 3,932 matches.

In the separate GPU throughput benchmark at batch size 2,048 and width 1,024, the \v{C}ech FFN processes 2,254,067 states/s and the Set Transformer processes 39,810 states/s (Table~S10).

\paragraph{Round-Phase Slices and Generality Beyond Counter-Strike}
On the CS2RB holdout, the benefits of scoreboard gating extend beyond the events that trigger calls (Fig.~S1(a)). Across seven game-state slices, the largest reductions in displayed log loss relative to 10-second polling occur on scoreboard transitions (55.03 mnat), in the final 10 s (20.03 mnat), after the plant (12.75 mnat), and in non-terminal mid-round states (6.62 mnat). During intact 5v5 openings and other quiet spells of at least 15 s, pure gating incurs a small loss penalty while making no additional calls. A uniform 30 s timeout halves that penalty while preserving the gain at transitions.

Games such as \emph{Dota 2} and \emph{League of Legends} also combine discrete events with gradual changes. Kills, towers, and neutral bosses could serve as event triggers, while changes in gold or experience could serve as cumulative triggers analogous to the team-health rule. A uniform timeout \(H\) could bound forecast age during quiet periods. Whether these signals offer a similar cost--accuracy trade-off requires evaluation in those games.

\section{Conclusion}\label{sec-conclusion}

On the CS2 holdout, the 12.0\% of states left stale across a scoreboard change accounted for 94.1\% of 10-second polling's excess log loss over always-fresh inference. By refreshing at those changes, \textsc{EventGate} made 43.4\% fewer calls and lowered displayed log loss by 0.00893 nats despite having older forecasts on average. Scoring both policies on the common LOCF display clock captures the stale intervals that policy-specific refresh times can miss. On native 2 Hz CS:GO, scoreboard gating eliminated 95.3\% of always-fresh calls at a cost of about 0.0032 nats. As trigger delay increased, gating matched the loss of five-second polling at 2.32 s and 10-second polling at 6.36 s. For these feeds, the crossovers support a practical deployment target of roughly half the polling interval. Below that range, prioritizing scoreboard changes can improve the display even when predictions are older on average.

\section*{DECLARATION OF AI USE}
GPT 6.2 Astra was used to assist with language editing and proofreading of figures and tables.

\IEEEtriggeratref{15}

\end{document}

\maketitle

\begin{center}\small Reference numbers, Figs.~1--7, and Algorithms~1--2 follow the main manuscript.\end{center}

\begin{table}[H]
\caption{Summary of Evaluation Cohorts Across CS2 (5 s Grid) and CS:GO (5 s Grid and Native 2 Hz Timeline)}
\label{table-1}
\centering\footnotesize
\setlength{\tabcolsep}{2.5pt}
\setlength{\tabbody}{\dimexpr\linewidth-30pt\relax}
\begin{tabular}{@{}L{0.160\tabbody}L{0.110\tabbody}L{0.180\tabbody}R{0.080\tabbody}R{0.080\tabbody}R{0.110\tabbody}L{0.280\tabbody}@{}}
\toprule
\textbf{Cohort} & \textbf{Game / Maps} & \textbf{Evaluation Window (UTC)} & \textbf{Matches} & \textbf{Rounds} & \textbf{Scored States} & \textbf{Clock \& Evaluation Role} \\
\midrule
\textbf{CS2RB Later Holdout} & CS2 (6 maps) & 2026-08-19 -- 2026-09-25 & 1,536 & 68,348 & 1,192,077 & All live 5 s states \(\cdot\) Primary holdout \\
CS2RB Original Test & CS2 (7 maps) & Chronological late 15\% (to 2026-08-18) & 1,048 & 40,679 & 711,651 & All live 5 s states \(\cdot\) Original test split \\
Local CS2 Inferno Refit & CS2 (Inferno) & 2026-07-19 -- 2026-08-18 & 80 & 1,710 & 32,415 & All live 5 s states \(\cdot\) Local verification \\
\midrule
CS:GO ESTA Temporal (5 s grid) & CS:GO (7 maps) & 2022-03-11 -- 2022-05-21 & 27 & 751 & 751 / 9,829 & 1-frame \& hybrid clocks (13,941 grid states) \\
CS:GO ESTA Additional (5 s grid) & CS:GO (7 maps) & 2021-01-20 -- 2022-05-22 (31 post-val) & 184 & 5,607 & 5,607 / 73,173 & 1-frame \& hybrid clocks (109,599 grid states) \\
\midrule
\textbf{CS:GO ESTA Native 2 Hz (Post-Val)} & CS:GO (7 maps) & 2022-03-11 -- 2022-05-22 (post-val) & 58 & 1,815 & 325,032 & All native 0.5 s frames \(\cdot\) Latency \& debounce \\
\textbf{CS:GO ESTA Native 2 Hz (All Disjoint)} & CS:GO (7 maps) & 2021-01-20 -- 2022-05-22 (27 test + 184 add.) & 211 & 6,358 & 1,133,411 & All native 0.5 s frames \(\cdot\) Primary 2 Hz study \\
\bottomrule
\end{tabular}
\par\smallskip
\begin{minipage}{\linewidth}\footnotesize
Notes: CS2RB matches count unique global HLTV match IDs across maps. ESTA models are trained on 124 matches and validated on 26 chronological matches (cutoff 2022-03-10 15:00 UTC); the 211 match-disjoint native 2 Hz matches combine the 27 temporal test matches and 184 additional unused matches (58 strictly post-validation).
\end{minipage}
\end{table}

\begin{table}[H]
\caption{Local Baseline Model Verification Across Five Architectures and Three Native Tasks (Reference Size, 2-Seed Mean)}
\label{table-2}
\centering\footnotesize
\setlength{\tabcolsep}{2.5pt}
\setlength{\tabbody}{\dimexpr\linewidth-35pt\relax}
\begin{tabular}{@{}L{0.190\tabbody}L{0.230\tabbody}R{0.090\tabbody}R{0.110\tabbody}R{0.090\tabbody}R{0.090\tabbody}R{0.100\tabbody}R{0.100\tabbody}@{}}
\toprule
\textbf{Task \& Test Split} & \textbf{Architecture (Input Family)} & \textbf{Log Loss} & \textbf{Temp-Cal. LL} & \textbf{Brier} & \textbf{AUC} & \textbf{Accuracy} & \textbf{ECE} \\
\midrule
\multirow{5}{=}{\raggedright CS2 Inferno 5 s Grid\newline{}(80 test matches \(\cdot\) 32,415 states)\newline{}Prior: 0.6899} & XGBoost (Aggregate) & 0.46130 & 0.46137 & 0.15650 & 0.8483 & 0.7477 & 0.0228 \\
 & \v{C}ech FFN (Aggregate) & 0.45233 & 0.45250 & 0.15339 & 0.8539 & 0.7484 & 0.0085 \\
 & Deep Sets (Player + Agg.) & 0.45210 & 0.45224 & 0.15354 & 0.8542 & 0.7483 & 0.0189 \\
 & Set Transformer (Player + Agg.) & \textbf{0.45180} & 0.45208 & 0.15366 & 0.8553 & 0.7483 & 0.0207 \\
 & ESTA DeepSet (Token-Only) & 0.49789 & 0.49820 & 0.17077 & 0.8166 & 0.7141 & 0.0122 \\
\midrule
\multirow{5}{=}{\raggedright CS:GO ESTA 1-Frame/Round\newline{}(27 test matches \(\cdot\) 751 states)\newline{}Prior: 0.6894} & XGBoost (Aggregate) & 0.45870 & 0.45916 & 0.15229 & 0.8588 & 0.7670 & 0.0271 \\
 & \v{C}ech FFN (Aggregate) & \textbf{0.44743} & 0.44807 & 0.14901 & 0.8654 & 0.7730 & 0.0465 \\
 & Deep Sets (Player + Agg.) & 0.45498 & 0.45489 & 0.15154 & 0.8622 & 0.7823 & 0.0524 \\
 & Set Transformer (Player + Agg.) & 0.44963 & 0.44928 & 0.14914 & 0.8644 & 0.7743 & 0.0237 \\
 & ESTA DeepSet (Token-Only) & 0.48685 & 0.48696 & 0.16276 & 0.8367 & 0.7423 & 0.0362 \\
\midrule
\multirow{5}{=}{\raggedright CS:GO ESTA Event/Interval\newline{}(27 test matches \(\cdot\) 9,829 states)\newline{}Prior: 0.6929} & XGBoost (Aggregate) & 0.48542 & 0.48421 & 0.16263 & 0.8417 & 0.7530 & 0.0241 \\
 & \v{C}ech FFN (Aggregate) & \textbf{0.47733} & 0.47662 & 0.15976 & 0.8469 & 0.7577 & 0.0204 \\
 & Deep Sets (Player + Agg.) & 0.48121 & 0.48034 & 0.16132 & 0.8435 & 0.7513 & 0.0209 \\
 & Set Transformer (Player + Agg.) & 0.48287 & 0.48200 & 0.16210 & 0.8422 & 0.7464 & 0.0197 \\
 & ESTA DeepSet (Token-Only) & 0.48629 & 0.48581 & 0.16266 & 0.8399 & 0.7520 & 0.0162 \\
\bottomrule
\end{tabular}
\par\smallskip
\begin{minipage}{\linewidth}\footnotesize
Notes: Bold marks the lowest raw test log loss within each task. \texttt{Temp-Cal. LL} applies validation-fitted temperature scaling [15].
Token-only ESTA DeepSet omits global clock and economy summaries on CS2 Inferno.
Verification on CS2RB's frozen 7-map original test archive reproduces Bishop's pooled player-minus-aggregate gap of \(-0.00174\) nats (95\% CI [\(-0.00241\), \(-0.00109\)]).
\end{minipage}
\end{table}

\clearpage

\begin{table}[H]
\caption{Main Cross-Cohort Comparison: Event Gate (\(\pi_{\mathrm{evt}}\)) vs. Validation-Selected 10-Second Periodic Timer (\(\pi_{\mathrm{per}}\)(10 s))}
\label{table-3}
\centering\footnotesize
\setlength{\tabcolsep}{2.5pt}
\setlength{\tabbody}{\dimexpr\linewidth-45pt\relax}
\begin{tabular}{@{}L{0.160\tabbody}R{0.063\tabbody}R{0.076\tabbody}R{0.100\tabbody}R{0.083\tabbody}R{0.093\tabbody}R{0.171\tabbody}R{0.084\tabbody}R{0.084\tabbody}R{0.086\tabbody}@{}}
\toprule
\textbf{Evaluation Cohort} & \textbf{Matches} & \textbf{Queries} & \textbf{Calls (Gate / 10 s)} & \textbf{Call Ratio (Saved)} & \textbf{Log Loss (Gate / 10 s)} & \textbf{Paired \(\Delta\) Log Loss (95\% CI)} & \textbf{Brier \(\Delta\)} & \textbf{Eq.-Rd \(\Delta\)} & \textbf{Age s (G / T)} \\
\midrule
\textbf{CS2RB Later Holdout (6 maps, 5 s)*} & 1,536 & 1,192,077 & 352,897 / 623,453 & 0.5660 (\textminus{}43.4\%) & 0.45627 / 0.46519 & \textbf{\textminus{}0.00893}\newline{}[\textminus{}0.00940, \textminus{}0.00846] & \textminus{}0.00341 & \textminus{}0.01079 & 14.1 / 2.4 \\
CS2RB Original Test (7 maps, 5 s) & 1,048 & 711,651 & 209,933 / 372,148 & 0.5641 (\textminus{}43.6\%) & 0.45434 / 0.46303 & \textbf{\textminus{}0.00869}\newline{}[\textminus{}0.00927, \textminus{}0.00810] & \textminus{}0.00337 & \textminus{}0.01039 & 14.1 / 2.4 \\
Local CS2 Inferno Refit (1 map, 5 s) & 80 & 32,415 & 8,782 / 16,675 & 0.5267 (\textminus{}47.3\%) & 0.45823 / 0.46497 & \textbf{\textminus{}0.00674}\newline{}[\textminus{}0.01001, \textminus{}0.00354] & \textminus{}0.00257 & \textminus{}0.00891 & 15.7 / 2.4 \\
CS:GO ESTA Temporal, 1-Frame (5 s grid) & 27 & 751 & 4,186 / 7,696 & 0.5439 (\textminus{}45.6\%) & 0.47777 / 0.47993 & \textbf{\textminus{}0.00215}\newline{}[\textminus{}0.01393, +0.01153] & \textminus{}0.00015 & \textminus{}0.00215 & 15.7 / 4.3 \\
CS:GO ESTA Temporal, Hybrid (5 s grid) & 27 & 9,829 & 4,186 / 7,309 & 0.5727 (\textminus{}42.7\%) & 0.51958 / 0.52328 & \textbf{\textminus{}0.00370}\newline{}[\textminus{}0.00863, +0.00082] & \textminus{}0.00165 & \textminus{}0.00573 & 17.4 / 3.8 \\
CS:GO ESTA Additional, 1-Frame (5 s grid)\(\dagger\) & 184 & 5,607 & 36,768 / 63,363 & 0.5803 (\textminus{}42.0\%) & 0.45347 / 0.46274 & \textbf{\textminus{}0.00928}\newline{}[\textminus{}0.01381, \textminus{}0.00476] & \textminus{}0.00367 & \textminus{}0.00928 & 16.0 / 4.4 \\
CS:GO ESTA Additional, Hybrid (5 s grid)\(\dagger\) & 184 & 73,173 & 36,768 / 60,438 & 0.6084 (\textminus{}39.2\%) & 0.49140 / 0.49982 & \textbf{\textminus{}0.00842}\newline{}[\textminus{}0.01042, \textminus{}0.00628] & \textminus{}0.00331 & \textminus{}0.00989 & 16.8 / 3.7 \\
\midrule
\textbf{CS:GO ESTA Native 2 Hz (post-val, 0.5 s)} & 58 & 325,032 & 13,509 / 18,092 & 0.7467 (\textminus{}25.3\%) & 0.46507 / 0.48617 & \textbf{\textminus{}0.02110}\newline{}[\textminus{}0.02399, \textminus{}0.01811] & --- & --- & 17.1 / 4.5 \\
\textbf{CS:GO ESTA Native 2 Hz (all disjoint, 0.5 s)\(\dagger\)} & 211 & 1,133,411 & 53,080 / 69,325 & 0.7657 (\textminus{}23.4\%) & 0.46857 / 0.48937 & \textbf{\textminus{}0.02079}\newline{}[\textminus{}0.02242, \textminus{}0.01915] & --- & --- & 16.8 / 4.5 \\
\bottomrule
\end{tabular}
\par\smallskip
\begin{minipage}{\linewidth}\footnotesize
Notes: * Holdout designated for the confirmatory comparisons.
Validation-selected player model shown for every cohort; negative \(\Delta\) favors \(\pi_{\mathrm{evt}}\); 95\% CIs are 10,000-draw paired global-match bootstraps. \(\dagger\) Match-disjoint out-of-sample CS:GO matches; the strictly chronological 58-match post-validation native 2 Hz row (\(-0.02110\) nats) and 31-match 5 s post-validation subsets (\(-0.02073\) 1-frame; \(-0.00849\) hybrid) also favor event gating and contain only matches played after the validation cutoff.
Brier and equal-round deltas are omitted (---) for the two native 2 Hz ESTA rows, whose continuous 0.5 s latency-sweep pipeline tracks state-weighted natural-log loss.
\end{minipage}
\end{table}

\begin{table}[H]
\caption{Per-Map CS2RB Later Holdout Breakdown: On-Time Event Gate (\(\pi_{\mathrm{evt}}\)) vs. 5-Second Delayed Signal (\(\pi_{\mathrm{del}}\)(5 s)) Against 10-Second Periodic Polling}
\label{table-4}
\centering\footnotesize
\setlength{\tabcolsep}{2.5pt}
\setlength{\tabbody}{\dimexpr\linewidth-35pt\relax}
\begin{tabular}{@{}L{0.100\tabbody}R{0.080\tabbody}R{0.120\tabbody}R{0.100\tabbody}R{0.130\tabbody}R{0.185\tabbody}R{0.185\tabbody}R{0.100\tabbody}@{}}
\toprule
\textbf{Map} & \textbf{Matches} & \textbf{Live States} & \textbf{Gate Call Ratio} & \textbf{Log Loss (Gate / 10 s)} & \textbf{On-Time Gate \(\Delta\) (95\% CI)} & \textbf{5 s Delayed \(\Delta\) (95\% CI)} & \textbf{Age s (G / T)} \\
\midrule
Ancient & 577 & 201,981 & 0.5829 & 0.44707 / 0.45733 & \textminus{}0.01026\newline{}[\textminus{}0.01123, \textminus{}0.00926] & +0.00519\newline{}[+0.00411, +0.00625] & 12.3 / 2.3 \\
Anubis & 342 & 133,957 & 0.5391 & 0.46293 / 0.47324 & \textminus{}0.01031\newline{}[\textminus{}0.01179, \textminus{}0.00883] & +0.00448\newline{}[+0.00294, +0.00600] & 14.1 / 2.3 \\
Dust2 & 690 & 261,314 & 0.5542 & 0.45813 / 0.46659 & \textminus{}0.00846\newline{}[\textminus{}0.00948, \textminus{}0.00747] & +0.00647\newline{}[+0.00541, +0.00751] & 15.4 / 2.4 \\
Inferno & 458 & 182,519 & 0.5280 & 0.46375 / 0.46984 & \textminus{}0.00609\newline{}[\textminus{}0.00741, \textminus{}0.00475] & +0.00795\newline{}[+0.00651, +0.00937] & 15.8 / 2.4 \\
Mirage & 616 & 224,726 & 0.5991 & 0.45208 / 0.46210 & \textminus{}0.01001\newline{}[\textminus{}0.01100, \textminus{}0.00903] & +0.00497\newline{}[+0.00388, +0.00606] & 13.5 / 2.4 \\
Nuke & 499 & 187,580 & 0.5807 & 0.45654 / 0.46515 & \textminus{}0.00861\newline{}[\textminus{}0.00972, \textminus{}0.00753] & +0.00664\newline{}[+0.00539, +0.00785] & 13.3 / 2.4 \\
\midrule
\textbf{Pooled (6 maps)} & \textbf{1,536} & \textbf{1,192,077} & \textbf{0.5660} & \textbf{0.45627 / 0.46519} & \textbf{\textminus{}0.00893}\newline{}[\textminus{}0.00940, \textminus{}0.00846] & \textbf{+0.00600}\newline{}[+0.00551, +0.00651] & \textbf{14.1 / 2.4} \\
\bottomrule
\end{tabular}
\par\smallskip
\begin{minipage}{\linewidth}\footnotesize
Notes: All maps use validation-selected player models and validation-selected 10-second timer phases (Table~\ref{table-a1}).
Negative \(\Delta\) favors the event policy; positive \(\Delta\) favors the 10-second periodic timer.
\end{minipage}
\end{table}

\clearpage

\begin{table}[H]
\caption{Five Prespecified Comparisons on the CS2RB Later Holdout (Bonferroni 99\% Match-Bootstrap CIs, FWER \(\leq\) 0.05)}
\label{table-5}
\centering\footnotesize
\setlength{\tabcolsep}{2.5pt}
\setlength{\tabbody}{\dimexpr\linewidth-20pt\relax}
\begin{tabular}{@{}L{0.370\tabbody}R{0.115\tabbody}R{0.195\tabbody}R{0.165\tabbody}L{0.155\tabbody}@{}}
\toprule
\textbf{Comparison Specified Before Holdout Evaluation} & \textbf{Point Estimate} & \textbf{99\% Match CI} & \textbf{Predeclared Margin} & \textbf{Outcome} \\
\midrule
Event gate minus 10 s periodic timer (display log loss) & \textminus{}0.00893 & [\textminus{}0.00953, \textminus{}0.00831] & \(<\) \textminus{}0.00100 nats & \textbf{Pass} \\
Event gate to 10 s periodic timer call ratio & 0.5660 & [0.5625, 0.5695] & \(<\) 0.6500 & \textbf{Pass} \\
5 s delayed trigger minus 10 s periodic timer (reversal) & +0.00600 & [+0.00535, +0.00666] & \(>\) 0.00000 nats & \textbf{Pass} \\
Equal-budget 3-slot block: event minus periodic & \textminus{}0.00511 & [\textminus{}0.00610, \textminus{}0.00412] & \(<\) \textminus{}0.00100 nats & \textbf{Pass} \\
Matched quiet-minus-changed player representation gap & \textminus{}0.00163 & [\textminus{}0.00269, \textminus{}0.00054] & \(<\) \textminus{}0.00100 nats & \emph{Below margin} \\
\bottomrule
\end{tabular}
\par\smallskip
\begin{minipage}{\linewidth}\footnotesize
We specified the five comparisons and their margins before evaluating the holdout and tested each at \(\alpha = 0.01\).
The adjusted intervals for all four primary refresh-scheduling contrasts clear their predeclared margins. The fifth prespecified contrast (testing an additional player-model margin during matched quiet intervals) is wholly negative under 99\% bounds ([\(-0.00269\), \(-0.00054\)]) while overlapping the \(-0.00100\) nats practical threshold.
\end{minipage}
\end{table}

\begin{table}[H]
\caption{Exact Bootstrapped Event-Trigger Latency Crossover Thresholds \(\Delta^{*}\) on Native 2 Hz ESTA Telemetry (10,000 Match-Clustered Draws)}
\label{table-6}
\centering\footnotesize
\setlength{\tabcolsep}{2.5pt}
\setlength{\tabbody}{\dimexpr\linewidth-30pt\relax}
\begin{tabular}{@{}L{0.150\tabbody}L{0.160\tabbody}L{0.160\tabbody}R{0.110\tabbody}R{0.160\tabbody}R{0.100\tabbody}R{0.160\tabbody}@{}}
\toprule
\textbf{Model \& Task} & \textbf{Cohort \& Query Clock} & \textbf{Event Policy} & \textbf{\(\Delta\)=0 vs. 5 s (mnat)} & \textbf{Crossover \(\Delta^{*}_{5\mathrm{s}}\) (95\% CI)} & \textbf{\(\Delta\)=0 vs. 10 s (mnat)} & \textbf{Crossover \(\Delta^{*}_{10\mathrm{s}}\) (95\% CI)} \\
\midrule
Set Transformer (1-frame) & All 211 matches (2 Hz clock) & Pure event gate & \textminus{}8.43 & \textbf{2.32 s}\newline{}[1.82, 2.75] s & \textminus{}20.79 & \textbf{6.36 s}\newline{}[5.79, 6.92] s \\
Set Transformer (1-frame) & All 211 matches (2 Hz clock) & Event + 30 s timeout & \textminus{}9.65 & \textbf{2.72 s}\newline{}[2.45, 2.97] s & \textminus{}22.02 & \textbf{7.25 s}\newline{}[6.78, 7.74] s \\
Set Transformer (1-frame) & Post-val 58 matches (strict) & Pure event gate & \textminus{}8.92 & \textbf{2.26 s}\newline{}[1.47, 3.09] s & \textminus{}21.10 & \textbf{6.35 s}\newline{}[5.25, 7.53] s \\
Set Transformer (1-frame) & Post-val 58 matches (strict) & Event + 30 s timeout & \textminus{}10.50 & \textbf{2.83 s}\newline{}[2.29, 3.42] s & \textminus{}22.68 & \textbf{7.35 s}\newline{}[6.39, 8.39] s \\
Set Transformer (1-frame) & Temporal test 27 matches & Pure event gate & \textminus{}5.62 & \textbf{1.10 s}\newline{}[0.32, 2.15] s & \textminus{}18.08 & \textbf{4.91 s}\newline{}[3.63, 6.94] s \\
Set Transformer (1-frame) & All 211m (native 1-frame clock) & Pure event gate & \textminus{}11.15 & \textbf{3.03 s}\newline{}[1.57, 4.35] s & \textminus{}21.38 & \textbf{6.38 s}\newline{}[4.89, 7.79] s \\
\midrule
Deep Sets (hybrid) & All 211 matches (2 Hz clock) & Pure event gate & \textminus{}7.96 & \textbf{2.41 s}\newline{}[1.96, 2.79] s & \textminus{}20.12 & \textbf{6.47 s}\newline{}[5.90, 7.00] s \\
Deep Sets (hybrid) & All 211 matches (2 Hz clock) & Event + 30 s timeout & \textminus{}8.64 & \textbf{2.65 s}\newline{}[2.41, 2.89] s & \textminus{}20.80 & \textbf{7.21 s}\newline{}[6.74, 7.70] s \\
Deep Sets (hybrid) & Post-val 58 matches (strict) & Pure event gate & \textminus{}8.09 & \textbf{2.29 s}\newline{}[1.58, 2.81] s & \textminus{}20.07 & \textbf{6.43 s}\newline{}[5.37, 7.39] s \\
Deep Sets (hybrid) & All 211m (native hybrid clock) & Pure event gate & \textminus{}34.39 & \textbf{2.06 s}\newline{}[1.37, 2.51] s & \textminus{}46.23 & \textbf{6.29 s}\newline{}[5.22, 7.29] s \\
\midrule
\v{C}ech FFN (1-frame, agg.) & All 211 matches (2 Hz clock) & Pure event gate & \textminus{}9.09 & \textbf{2.58 s}\newline{}[2.08, 2.99] s & \textminus{}21.03 & \textbf{6.59 s}\newline{}[6.00, 7.16] s \\
\v{C}ech FFN (hybrid, agg.) & All 211 matches (2 Hz clock) & Pure event gate & \textminus{}8.61 & \textbf{2.37 s}\newline{}[1.91, 2.76] s & \textminus{}21.22 & \textbf{6.56 s}\newline{}[5.99, 7.11] s \\
\bottomrule
\end{tabular}
\par\smallskip
\begin{minipage}{\linewidth}\footnotesize
Notes: Crossover \(\Delta^{*}_{T}\) is the end-to-end event trigger latency (seconds) at which displayed log loss equals the validation-selected period-\(T\) periodic timer on the identical scoring clock; all 10,000 bootstrap replicates produced finite roots (valid fraction = 1.000 across all rows).
\end{minipage}
\end{table}

\clearpage

\begin{table}[H]
\caption{Empirical Comparison of Four Causal Debounce Architectures on Native 2 Hz ESTA (211 Matches, 1,133,411 Frames, Set Transformer, Timeout = 0)}
\label{table-7}
\centering\footnotesize
\setlength{\tabcolsep}{2.5pt}
\setlength{\tabbody}{\dimexpr\linewidth-30pt\relax}
\begin{tabular}{@{}L{0.290\tabbody}R{0.095\tabbody}R{0.085\tabbody}R{0.105\tabbody}R{0.105\tabbody}R{0.155\tabbody}R{0.165\tabbody}@{}}
\toprule
\textbf{Debounce Policy \& Window \(W\)} & \textbf{Total Calls} & \textbf{Rate (Hz)} & \textbf{Calls vs. Gate} & \textbf{Display LL} & \textbf{\(\Delta\) vs. Unthrottled (mnat)} & \textbf{\(\Delta\) vs. 10 s Timer (mnat)} \\
\midrule
Unthrottled 2 Hz gate (ref.) & 53,080 & 0.0937 & 0.0\% (ref) & 0.46857 & 0.00 (ref) & \textbf{\textminus{}20.79}\newline{}[\textminus{}22.42, \textminus{}19.15] \\
\midrule
Coalesce (lead + trail), W = 1.0 s & 52,706 & 0.0930 & \textminus{}0.7\% & 0.46879 & +0.22\newline{}[+0.12, +0.32] & \textbf{\textminus{}20.58}\newline{}[\textminus{}22.20, \textminus{}18.95] \\
Coalesce (lead + trail), W = 2.0 s & 51,064 & 0.0901 & \textminus{}3.8\% & 0.46958 & +1.01\newline{}[+0.79, +1.24] & \textbf{\textminus{}19.78}\newline{}[\textminus{}21.40, \textminus{}18.14] \\
Coalesce (lead + trail), W = 5.0 s & 45,970 & 0.0811 & \textminus{}13.4\% & 0.47490 & +6.32\newline{}[+5.79, +6.86] & \textbf{\textminus{}14.47}\newline{}[\textminus{}16.10, \textminus{}12.78] \\
\midrule
Fixed-window trailing defer, W = 1.0 s & 46,800 & 0.0826 & \textminus{}11.8\% & 0.47302 & +4.45\newline{}[+4.02, +4.88] & \textbf{\textminus{}16.35}\newline{}[\textminus{}17.96, \textminus{}14.70] \\
Fixed-window trailing defer, W = 2.0 s & 42,313 & 0.0747 & \textminus{}20.3\% & 0.47651 & +7.94\newline{}[+7.37, +8.51] & \textbf{\textminus{}12.85}\newline{}[\textminus{}14.43, \textminus{}11.25] \\
Fixed-window trailing defer, W = 5.0 s & 35,518 & 0.0627 & \textminus{}33.1\% & 0.48707 & +18.49\newline{}[+17.65, +19.35] & \textbf{\textminus{}2.30}\newline{}[\textminus{}3.90, \textminus{}0.64] \\
\midrule
Refractory cooldown (drop), W = 1.0 s & 47,627 & 0.0840 & \textminus{}10.3\% & 0.47478 & +6.21\newline{}[+4.99, +7.43] & \textbf{\textminus{}14.59}\newline{}[\textminus{}16.67, \textminus{}12.55] \\
Refractory cooldown (drop), W = 2.0 s & 43,771 & 0.0772 & \textminus{}17.5\% & 0.48146 & +12.89\newline{}[+11.18, +14.60] & \textbf{\textminus{}7.91}\newline{}[\textminus{}10.35, \textminus{}5.44] \\
Refractory cooldown (drop), W = 5.0 s & 37,940 & 0.0669 & \textminus{}28.5\% & 0.49341 & +24.84\newline{}[+22.78, +26.88] & \textbf{+4.04}\newline{}[+1.48, +6.64] \\
\midrule
Resetting trailing debounce, W = 2.0 s & 40,355 & 0.0712 & \textminus{}24.0\% & 0.47972 & +11.15\newline{}[+10.49, +11.82] & \textbf{\textminus{}9.65}\newline{}[\textminus{}11.23, \textminus{}8.03] \\
Resetting trailing debounce, W = 5.0 s & 32,217 & 0.0568 & \textminus{}39.3\% & 0.49860 & +30.03\newline{}[+28.78, +31.28] & \textbf{+9.23}\newline{}[+7.41, +11.11] \\
\bottomrule
\end{tabular}
\par\smallskip
\begin{minipage}{\linewidth}\footnotesize
Notes: Unthrottled 2 Hz fresh loss is 0.46536 nats (2.00 Hz); 5 s periodic is 0.47700 nats (0.2242 Hz); 10 s periodic is 0.48937 nats (0.1223 Hz).
Refractory cooldown (\(\pi_{\mathrm{cool}}\)) is strictly dominated by fixed-window trailing deferral (\(\pi_{\mathrm{trail}}\)) at every window \(W \geq 1.0\) s and trails 10 s periodic polling at \(W = 5.0\) s.
\end{minipage}
\end{table}

\clearpage

\begin{table}[H]
\caption{Extended Causal Baselines on CS2RB Later Holdout (1,192,077 States): Health and Clock Triggers, Phase-Aware Timers, and Cascade Gating}
\label{table-8}
\centering\footnotesize
\setlength{\tabcolsep}{2.5pt}
\setlength{\tabbody}{\dimexpr\linewidth-40pt\relax}
\begin{tabular}{@{}L{0.200\tabbody}L{0.130\tabbody}R{0.078\tabbody}R{0.078\tabbody}R{0.086\tabbody}R{0.090\tabbody}R{0.178\tabbody}R{0.080\tabbody}R{0.080\tabbody}@{}}
\toprule
\textbf{Refresh Policy} & \textbf{Family} & \textbf{Heavy Calls} & \textbf{Agg. Calls} & \textbf{Display LL} & \textbf{Excess vs. Fresh} & \textbf{\(\Delta\) vs. Gate (mnat, 95\% CI)} & \textbf{\(\Delta\) vs. 10 s} & \textbf{Disp. ECE} \\
\midrule
Always-fresh player (5 s) & Upper bound & 100.00\% & 0.0\% & 0.45124 & +0.00 & \textminus{}5.03\newline{}[\textminus{}5.42, \textminus{}4.64] & \textminus{}13.96 & 0.00270 \\
10 s periodic timer (val. phase) & Periodic & 52.30\% & 0.0\% & 0.46519 & +13.96 & +8.93\newline{}[+8.46, +9.40] & 0.00 (ref) & 0.00287 \\
20 s periodic timer (val. phase) & Periodic & 28.35\% & 0.0\% & 0.48956 & +38.33 & +33.30\newline{}[+32.61, +33.97] & +24.37 & 0.00427 \\
\midrule
\textbf{Scoreboard event gate} & Core event & 29.60\% & 0.0\% & 0.45627 & +5.03 & 0.00 (ref) & \textminus{}8.93 & 0.00433 \\
Event + 30 s uniform timeout & Uniform timeout & 34.84\% & 0.0\% & 0.45470 & +3.47 & \textminus{}1.56\newline{}[\textminus{}1.79, \textminus{}1.33] & \textminus{}10.49 & 0.00346 \\
Event + 20 s uniform timeout & Uniform timeout & 40.11\% & 0.0\% & 0.45366 & +2.43 & \textminus{}2.60\newline{}[\textminus{}2.89, \textminus{}2.31] & \textminus{}11.53 & 0.00327 \\
Event + 15 s uniform timeout & Uniform timeout & 46.51\% & 0.0\% & 0.45307 & +1.83 & \textminus{}3.20\newline{}[\textminus{}3.52, \textminus{}2.88] & \textminus{}12.13 & 0.00316 \\
Event + 10 s uniform timeout & Uniform timeout & 59.45\% & 0.0\% & 0.45229 & +1.05 & \textminus{}3.98\newline{}[\textminus{}4.32, \textminus{}3.62] & \textminus{}12.90 & 0.00296 \\
\midrule
Event + cum. team HP drop \(\geq\) 50 & Health and clock & 32.79\% & 0.0\% & 0.45545 & +4.21 & \textminus{}0.82\newline{}[\textminus{}1.01, \textminus{}0.63] & \textminus{}9.74 & 0.00441 \\
Event + low-clock endgame entry & Health and clock & 31.74\% & 0.0\% & 0.45557 & +4.33 & \textminus{}0.70\newline{}[\textminus{}0.76, \textminus{}0.64] & \textminus{}9.62 & 0.00421 \\
Event + HP \(\geq\) 50 + endgame entry & Health and clock & 34.85\% & 0.0\% & 0.45483 & +3.59 & \textminus{}1.44\newline{}[\textminus{}1.63, \textminus{}1.24] & \textminus{}10.37 & 0.00431 \\
Event + HP \(\geq\) 50 + 30 s timeout & Health and clock & 37.25\% & 0.0\% & 0.45419 & +2.96 & \textminus{}2.07\newline{}[\textminus{}2.34, \textminus{}1.81] & \textminus{}11.00 & 0.00370 \\
Event + HP \(\geq\) 50 + 10 s end. + 30 s to. & Health and clock & 39.74\% & 0.0\% & 0.45396 & +2.73 & \textminus{}2.30\newline{}[\textminus{}2.57, \textminus{}2.04] & \textminus{}11.23 & 0.00358 \\
\midrule
Phase: 5v5 15 s poll + event & Phase-aware & 38.80\% & 0.0\% & 0.45499 & +3.76 & \textminus{}1.27\newline{}[\textminus{}1.52, \textminus{}1.03] & \textminus{}10.20 & 0.00346 \\
Phase: 5v5 15 s + combat 30 s & Phase-aware & 40.91\% & 0.0\% & 0.45417 & +2.94 & \textminus{}2.09\newline{}[\textminus{}2.38, \textminus{}1.81] & \textminus{}11.02 & 0.00320 \\
Phase: 5v5 15 s + c. 30 s + end. 10 s + HP \(\geq\) 50 & Phase-aware & 44.94\% & 0.0\% & 0.45354 & +2.30 & \textminus{}2.73\newline{}[\textminus{}3.03, \textminus{}2.42] & \textminus{}11.66 & 0.00325 \\
\midrule
Always-fresh aggregate (0\% heavy) & 100\% agg. ref. & 0.0\% & 100.0\% & 0.45296 & +1.73 & \textminus{}3.30\newline{}[\textminus{}3.89, \textminus{}2.71] & \textminus{}12.23 & 0.00571 \\
Cascade (val.-matched to gate rate) & 100\% agg. + player & 29.69\% & 100.0\% & 0.45574 & +4.51 & \textminus{}0.52\newline{}[\textminus{}0.86, \textminus{}0.19] & \textminus{}9.45 & 0.00587 \\
Cascade (val.-matched to +30 s rate) & 100\% agg. + player & 34.54\% & 100.0\% & 0.45430 & +3.07 & \textminus{}1.96\newline{}[\textminus{}2.30, \textminus{}1.62] & \textminus{}10.89 & 0.00472 \\
Cascade (\(\vert\Delta p_{\mathrm{agg}}\vert > 0.02\)) & 100\% agg. + player & 44.31\% & 100.0\% & 0.45283 & +1.59 & \textminus{}3.44\newline{}[\textminus{}3.78, \textminus{}3.09] & \textminus{}12.37 & 0.00373 \\
Hybrid: cascade (\(\delta = 0.05\)) \(\lor\) event & 100\% agg. + player & 36.22\% & 100.0\% & 0.45317 & +1.93 & \textminus{}3.10\newline{}[\textminus{}3.38, \textminus{}2.82] & \textminus{}12.02 & 0.00388 \\
Hybrid: cascade (\(\delta = 0.03\)) \(\lor\) event & 100\% agg. + player & 41.87\% & 100.0\% & 0.45254 & +1.31 & \textminus{}3.72\newline{}[\textminus{}4.04, \textminus{}3.41] & \textminus{}12.65 & 0.00317 \\
\bottomrule
\end{tabular}
\par\smallskip
\begin{minipage}{\linewidth}\footnotesize
Notes: Heavy Calls and Agg. Calls report percentages of the 1,192,077 five-second snapshots on which the validation-selected player model and aggregate model are invoked, respectively.
Displayed ECE is 10-bin expected calibration error computed directly on LOCF displayed probabilities.
Per-map cascade thresholds selected on validation data \(\delta^{*}\) appear in Table~\ref{table-a1}.
\end{minipage}
\end{table}

\clearpage

\begin{table}[H]
\caption{Results for Exact-Age Controls, Deployable Equal-Budget Blocks, Selection Bias, Cross-Architecture Contrasts, Oracle-Phase Tests, and Width Scaling}
\label{table-9}
\centering\footnotesize
\setlength{\tabcolsep}{2.5pt}
\setlength{\tabbody}{\dimexpr\linewidth-30pt\relax}
\begin{tabular}{@{}L{0.130\tabbody}L{0.220\tabbody}L{0.100\tabbody}R{0.095\tabbody}R{0.125\tabbody}R{0.140\tabbody}R{0.190\tabbody}@{}}
\toprule
\textbf{Analysis} & \textbf{Comparison (Left vs. Right)} & \textbf{Split} & \textbf{Queries} & \textbf{Calls (L / R)} & \textbf{Log Loss (L / R)} & \textbf{Paired \(\Delta\) (95\% CI)} \\
\midrule
Exact-age control & Event gate vs. exact-age yoked swap & CS2RB Holdout & 1,192,077 & 352,897 (equal) & 0.45627 / 0.50420 & \textbf{\textminus{}0.04794}\newline{}[\textminus{}0.04906, \textminus{}0.04683] \\
Exact-count control & Event gate vs. circular segment rotation & CS2RB Holdout & 1,192,077 & 352,897 (equal) & 0.45627 / 0.52383 & \textbf{\textminus{}0.06757}\newline{}[\textminus{}0.06880, \textminus{}0.06637] \\
\midrule
Equal-budget blocks & 3-slot complete (15 s): event vs. val. periodic & CS2RB Holdout & 1,055,793 & 351,931 (equal) & 0.48291 / 0.48802 & \textbf{\textminus{}0.00511}\newline{}[\textminus{}0.00587, \textminus{}0.00438] \\
Equal-budget blocks & 3-slot complete (15 s): event vs. age-matched placebo & CS2RB Holdout & 1,055,793 & 351,931 (equal) & 0.48291 / 0.49226 & \textbf{\textminus{}0.00935}\newline{}[\textminus{}0.01010, \textminus{}0.00863] \\
Equal-budget blocks & 2-slot complete (10 s): event vs. val. periodic & CS2RB Holdout & 1,091,072 & 545,536 (equal) & 0.46219 / 0.46545 & \textbf{\textminus{}0.00326} \\
Equal-budget blocks & 4-slot complete (20 s): event vs. val. periodic & CS2RB Holdout & 1,020,516 & 255,129 (equal) & 0.50180 / 0.50683 & \textbf{\textminus{}0.00503} \\
Equal-budget blocks & 3-slot complete (15 s): event vs. val. periodic & CS2RB Orig. & 627,303 & 209,101 (equal) & 0.48065 / 0.48555 & \textbf{\textminus{}0.00490}\newline{}[\textminus{}0.00592, \textminus{}0.00391] \\
Equal-budget blocks & 3-slot complete (15 s): event vs. val. periodic & CS:GO Hybrid (184m) & 62,754 & 29,838 (equal) & 0.51323 / 0.51776 & \textbf{\textminus{}0.00453}\newline{}[\textminus{}0.00778, \textminus{}0.00113] \\
\midrule
Selection bias & Scoring ONLY at 3-slot refresh ticks (sign flip) & CS2RB Holdout & 351,931 & 351,931 (equal) & 0.45972 / 0.43131 & \textbf{+0.02842} \\
Selection bias & Scoring ONLY at 3-slot refresh ticks (sign flip) & CS2RB Orig. & 209,101 & 209,101 (equal) & 0.45781 / 0.42948 & \textbf{+0.02833} \\
\midrule
Cross-architecture & Event-gated aggregate vs. 10 s periodic player & CS2RB Holdout & 1,192,077 & 352,897 / 623,453 & 0.45691 / 0.46519 & \textbf{\textminus{}0.00829}\newline{}[\textminus{}0.00895, \textminus{}0.00764] \\
Cross-architecture & 3-slot complete: event agg. vs. periodic player & CS2RB Holdout & 1,055,793 & 351,931 (equal) & 0.48468 / 0.48802 & \textbf{\textminus{}0.00334}\newline{}[\textminus{}0.00426, \textminus{}0.00243] \\
\midrule
Oracle-phase / tuned & Selected player: gate vs. test-oracle 10 s & CS2RB Orig. & 711,651 & 209,933 / 381,066 & 0.45434 / 0.46266 & \textbf{\textminus{}0.00832}\newline{}[\textminus{}0.00891, \textminus{}0.00771] \\
Oracle-phase / tuned & Publisher-tuned XGBoost: gate vs. oracle 10 s & CS2RB Orig. & 711,651 & 209,933 / 381,066 & 0.45493 / 0.46412 & \textbf{\textminus{}0.00919}\newline{}[\textminus{}0.00969, \textminus{}0.00868] \\
Oracle-phase / tuned & Publisher-tuned MLP: gate vs. oracle 10 s & CS2RB Orig. & 711,651 & 209,933 / 383,535 & 0.45630 / 0.46462 & \textbf{\textminus{}0.00831}\newline{}[\textminus{}0.00891, \textminus{}0.00771] \\
\midrule
Width scaling & Inferno Set Transformer w128 (295K params) & Inferno Holdout & 182,519 & 49,526 / 93,802 & 0.46317 / 0.46932 & \textbf{\textminus{}0.00615}\newline{}[\textminus{}0.00740, \textminus{}0.00488] \\
Width scaling & Inferno Set Transformer w512 (4.29M params) & Inferno Holdout & 182,519 & 49,526 / 98,388 & 0.46259 / 0.46944 & \textbf{\textminus{}0.00685}\newline{}[\textminus{}0.00818, \textminus{}0.00554] \\
Width scaling & Inferno \v{C}ech FFN w512 (558K params) & Inferno Holdout & 182,519 & 49,526 / 93,802 & 0.46186 / 0.46885 & \textbf{\textminus{}0.00699}\newline{}[\textminus{}0.00829, \textminus{}0.00569] \\
\bottomrule
\end{tabular}
\par\smallskip
\begin{minipage}{\linewidth}\footnotesize
Notes: Negative \(\Delta\) favors the left-hand event schedule.
Equal-budget rows spend one discretionary call per complete \(k\)-slot block; bootstrap CIs were pre-specified for \(k = 3\) complete blocks.
Scaling runs evaluate seeds \{7, 123\} on full CS2RB Inferno (1,093 train / 458 holdout matches).
\end{minipage}
\end{table}

\clearpage

\begin{table}[H]
\caption{Measured CPU and GPU Inference Latency and Estimated Concurrent-Match Capacity on 2 Hz Feeds}
\label{table-10}
\centering\footnotesize
\setlength{\tabcolsep}{2.5pt}
\setlength{\tabbody}{\dimexpr\linewidth-30pt\relax}
\begin{tabular}{@{}L{0.210\tabbody}L{0.170\tabbody}R{0.100\tabbody}R{0.110\tabbody}R{0.120\tabbody}R{0.145\tabbody}R{0.145\tabbody}@{}}
\toprule
\textbf{Model Configuration (Size)} & \textbf{Hardware \& Batch} & \textbf{Batch Med. (ms)} & \textbf{Per-State (ms)} & \textbf{Throughput (st/s)} & \textbf{Est. Matches (2 Hz Fresh)} & \textbf{Est. Matches (2 Hz Gate)} \\
\midrule
XGBoost (ref., 120 trees) & 1 CPU thread, B = 1 & 0.044 & 0.0440 & 22,724 & 11,362 & \textbf{242,617} \\
\v{C}ech FFN (w64, 12.4K) & 1 CPU thread, B = 1 & 0.023 & 0.0228 & 43,861 & 21,930 & \textbf{468,276} \\
Deep Sets (w64, 33.3K) & 1 CPU thread, B = 1 & 0.030 & 0.0304 & 32,928 & 16,464 & \textbf{351,558} \\
Set Transformer (w64, 87.9K) & 1 CPU thread, B = 1 & 0.112 & 0.1121 & 8,923 & 4,461 & \textbf{95,264} \\
\midrule
Set Transformer (w512, 4.29M) & 1 CPU thread, B = 256 & 183.998 & 0.7187 & 1,391 & 696 & \textbf{14,854} \\
Set Transformer (w1024, 17.0M) & 1 CPU thread, B = 256 & 695.111 & 2.7153 & 368 & 184 & \textbf{3,932} \\
\midrule
\v{C}ech FFN (w1024, 2.16M) & RTX 5070 GPU, B = 2,048 & 0.909 & 0.0004 & 2,254,067 & 1,127,033 & \textbf{24,065,455} \\
Set Transformer (w512, 4.29M) & RTX 5070 GPU, B = 2,048 & 15.394 & 0.0075 & 133,038 & 66,519 & \textbf{1,420,372} \\
Set Transformer (w1024, 17.0M) & RTX 5070 GPU, B = 2,048 & 51.444 & 0.0251 & 39,810 & 19,905 & \textbf{425,029} \\
\bottomrule
\end{tabular}
\par\smallskip
\begin{minipage}{\linewidth}\footnotesize
Notes: Measured on idle AMD Ryzen 7 9800X3D CPU and NVIDIA RTX 5070 GPU (including H2D/D2H transfers on CUDA).
In a loop of 100,000 comparisons on an unchanged 5v5 scoreboard with the bomb unplanted, the event check averaged 14.4 ns per iteration.
We estimate concurrent-match capacity by dividing steady-state throughput by the mean per-match call rate (2.00 Hz fresh vs. 0.0937 Hz unthrottled 2 Hz event gate, a 21.4\(\times\) multiplier).
\end{minipage}
\end{table}

\begin{figure}[H]
\centering
\includegraphics[width=\linewidth]{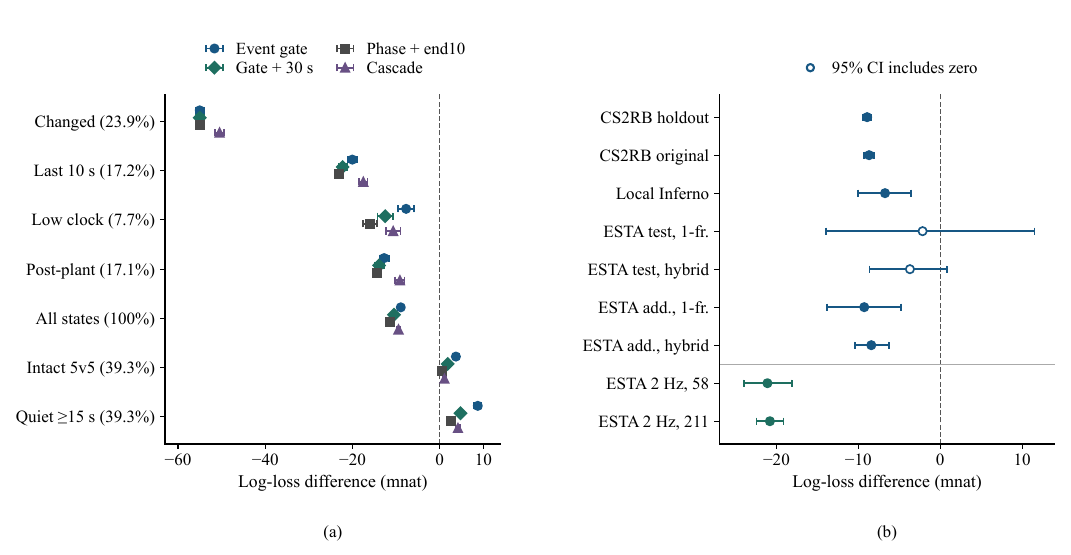}
\caption{Slice heterogeneity across extended baselines and cross-cohort synthesis. (a) Game-state slice comparison on CS2RB holdout (paired \(\Delta\) log loss vs. 10 s timer): uniform timeouts and phase+endgame schedules cut quiet-period drift while preserving full event-transition gains, whereas cascade gating concedes +4.56 mnat relative to pure event gating on transitions and +3.63 mnat post-plant. (b) Cross-cohort forest plot spanning 5-second CS2/CS:GO grids and native 2 Hz ESTA cohorts (58 strictly post-validation and 211 disjoint matches); hollow circles denote the 27-match 5 s splits.}
\label{fig-s1}
\end{figure}

\clearpage

\section*{Appendix A. Features, Training Settings, and Refresh Policies}
\renewcommand{\thetable}{A-\Roman{table}}\renewcommand{\theHtable}{A.\arabic{table}}\setcounter{table}{0}

\emph{Feature inventories.} CS2RB provides 28 team-level aggregate features (\texttt{ct\_\allowbreak{}alive}, \texttt{t\_\allowbreak{}alive}, \texttt{ct\_\allowbreak{}hp}, \texttt{t\_\allowbreak{}hp}, \texttt{elapsed\_\allowbreak{}s}, \texttt{planted}, \texttt{time\_\allowbreak{}since\_\allowbreak{}plant}, \texttt{site\_\allowbreak{}a}, \texttt{site\_\allowbreak{}b}, team equipment/buy/pistol indicators, and minimum/mean bombsite distances, spread, on-site counts, and vertical spread) plus \(10 \times 10\) per-player tokens (\texttt{side}, 3D coordinates, yaw sine/cosine, \texttt{hp}, \texttt{alive}, 2D velocity). ESTA uses 31 global features (24 round/economy/utility indicators plus 7 one-hot map indicators) and \(10 \times 40\) per-player tokens matching the official ESTA layout [5].

\emph{Training hyperparameters.} Local baseline and scaling fits share a 40-checkpoint cap (1 epoch/checkpoint for neural networks, 20 trees/checkpoint for XGBoost), early stopping patience 4 on validation log loss (minimum delta \(10^{-4}\)), seeds \{7, 123\}, and task-matched batch sizes (2,048 on CS2; 32 on 1-frame ESTA; 512 on hybrid ESTA). XGBoost uses \texttt{max\_\allowbreak{}depth} 7 (reference), learning rate 0.05, subsample/colsample 0.9, and \texttt{hist} splitting. \v{C}ech FFN uses hidden layers [128, 64] (reference) up to [1024, 512] (width 512) with BatchNorm, SiLU, Dropout 0.38435, and AdamW (lr = 0.001067, wd = 0.002419).
Deep Sets and Set Transformer use latent widths 64 (reference, 4 heads), 128, and 512 with Adam (lr = \(10^{-3}\), wd = \(10^{-5}\)).

\emph{Selection of refresh parameters.} Table~\ref{table-a1} records all per-map CS2RB validation selections (100\% training scale), including periodic phases, 3-slot block deadlines, and matched cascade thresholds \(\delta^{*}\). On native 2 Hz ESTA (1-frame Set Transformer and hybrid Deep Sets), we used validation matches to select the 5 s periodic phase at slot 4 (2.0 s offset), the 10 s periodic phase at slot 14 (7.0 s offset), and the rate-matched cascade threshold at \(\delta^{*} = 0.0600\) for both models.

\begin{table}[H]
\caption{CS2RB Models and Refresh Parameters Selected on Validation Matches for Each Map (100\% Training Data)}
\label{table-a1}
\centering\footnotesize
\setlength{\tabcolsep}{2.5pt}
\setlength{\tabbody}{\dimexpr\linewidth-35pt\relax}
\begin{tabular}{@{}L{0.100\tabbody}L{0.165\tabbody}R{0.090\tabbody}R{0.140\tabbody}R{0.140\tabbody}L{0.165\tabbody}R{0.100\tabbody}R{0.100\tabbody}@{}}
\toprule
\textbf{Map} & \textbf{Selected Player} & \textbf{10 s Phase} & \textbf{15 s / 20 s Phase} & \textbf{\(k\)=3 Per. / Deadl.} & \textbf{Selected Agg. (10 s)} & \textbf{Cascade \(\delta^{*}_{\mathrm{gate}}\)} & \textbf{Cascade \(\delta^{*}_{\mathrm{to30}}\)} \\
\midrule
Ancient & Set Transformer & phase 0 & 0 / 3 & slot 2 / slot 2 & XGBoost (phase 0) & 0.0500 & 0.0375 \\
Anubis & Deep Sets & phase 0 & 2 / 3 & slot 2 / slot 2 & MLP (phase 0) & 0.0650 & 0.0475 \\
Dust2 & Set Transformer & phase 1 & 0 / 3 & slot 2 / slot 2 & XGBoost (phase 1) & 0.0500 & 0.0350 \\
Inferno & Set Transformer & phase 1 & 0 / 0 & slot 2 / slot 2 & XGBoost (phase 1) & 0.0550 & 0.0350 \\
Mirage & Set Transformer & phase 1 & 2 / 1 & slot 2 / slot 2 & XGBoost (phase 1) & 0.0500 & 0.0350 \\
Nuke & Set Transformer & phase 1 & 2 / 3 & slot 2 / slot 2 & XGBoost (phase 1) & 0.0450 & 0.0300 \\
Overpass (orig. only) & Set Transformer & phase 1 & 0 / 0 & slot 2 / slot 2 & MLP (phase 0) & 0.0650 & 0.0425 \\
\bottomrule
\end{tabular}
\par\smallskip
\begin{minipage}{\linewidth}\footnotesize
Notes: All parameters were selected on chronological validation splits prior to evaluating test or holdout partitions.
Ancient and Anubis selected 10 s phase 0 (calling on even slots 0, 2, 4, \(\ldots\)) while the remaining maps selected phase 1 (0, 1, 3, 5, \(\ldots\)).
Cascade thresholds \(\delta^{*}_{\mathrm{gate}}\) and \(\delta^{*}_{\mathrm{to30}}\) match the validation call rate of \(\pi_{\mathrm{evt}}\) and \(\pi_{\mathrm{to}}\)(30 s), respectively.
\end{minipage}
\end{table}